%% file: paper.tex
\documentclass[]{moworld}
\microtypesetup{expansion=false}
\usepackage[T1]{fontenc}
\usepackage[toc,page,header]{appendix}
\usepackage{wrapfig}
\usepackage{multirow}
\usepackage{makecell}
\usepackage{xcolor}
\usepackage{colortbl}
\usepackage{graphicx}
\usepackage{subcaption}

\input{commands.tex}
\input{math_commands.tex}

\definecolor{colorfirst}{rgb}{.866,.945, 0.831}
\definecolor{colorsecond}{rgb}{1, 0.98, 0.83}
\definecolor{colorthird}{rgb}{0.76, 0.87, 0.92}
\definecolor{colorcite}{rgb}{0.212, 0.490, 0.741}

\usepackage{cleveref}
\crefname{figure}{Fig.}{Figs.}
\crefname{table}{Tab.}{Tabs.}
\crefname{equation}{Eq.}{Eqs.}
\crefname{section}{Sec.}{Secs.}

\title{MoWorld-1.5: A Reconstruction-Native World Model for Navigable 3D Worlds}

\author{MoWorld Team, Moxin Technology}
\abstract{\input{sections/0-abstract}}

\begin{document}
\maketitle
\input{sections/1-introduction}
\input{sections/2-MoPano-360-gen}
\input{sections/2-MoPano-360-recons}
\input{sections/3-MoLM-vlm}

\input{sections/4-MoNav-vlm}

\input{sections/5-MoWorld}
\input{sections/6-MoSpace-recons}

\input{sections/6-MoSpace-refine}
\input{sections/7-Efficient}
\input{sections/8-Experienments}

\input{sections/9-Discussion}
\input{sections/10-Conclusion}
\input{sections/11-Contributors}

\clearpage
\bibliographystyle{plainnat}
\bibliography{main}
\clearpage



\end{document}

%% file: math_commands.tex
\usepackage{amsmath,amsfonts,bm}

\usepackage{xspace}

\newcommand{\markedblanklines}[2][\textbullet]{
  \par
  \begingroup
  \setlength{\parskip}{0pt}
  \setlength{\parindent}{0pt}
  \count0=0
  \loop
    \ifnum\count0<#2
      #1\hspace{1em}\rule{0pt}{\baselineskip}\par
      \advance\count0 by 1
  \repeat
  \endgroup
}

\def\eqref#1{equation~\ref{#1}}

\def\1{\bm{1}}

\def\rf{{\textnormal{f}}}

\DeclareMathAlphabet{\mathsfit}{\encodingdefault}{\sfdefault}{m}{sl}
\SetMathAlphabet{\mathsfit}{bold}{\encodingdefault}{\sfdefault}{bx}{n}

%% file: sections/0-abstract.tex
Building interactive and simulation-ready 3D worlds from limited observations is a central goal of world models. 
Prevailing video generation-centered methods constrain spatial consistency, geometric fidelity, and inference costs.
In this work, we introduce a reconstruction-native world model, \textcolor{moblue}{\textbf{MoWorld-1.5}}, which unifies 
generative observation expansion and explicit 3D reconstruction, producing a persistent, navigable, and renderable spatial representation rather than transient video frames. 
Specifically, MoWorld-1.5 is realized through a multi-stage pipeline.
First, we perform \textcolor{moblue}{\textit{World Prior Initialization}} with \textcolor{moblue}{\textbf{MoPano-360}} to enhance panorama fidelity and object richness, laying the foundation for the initial structure of the 3D scene.
Next, \textcolor{moblue}{\textbf{MoLM}} carries out \textcolor{moblue}{\textit{World Interpretation}}, 
grounding the world in semantic understanding and reasoning, upon which \textcolor{moblue}{\textbf{MoNav}} 
plans exploratory \textcolor{moblue}{\textit{World Navigation}}. 
Then, in \textcolor{moblue}{\textit{World Generation}}, we upgrade the geometric memory mechanism of 
\textcolor{moblue}{\textbf{MoWorld}} to explicitly enforce cross-view spatial consistency, expanding into unobserved regions. 
Finally, \textcolor{moblue}{\textbf{MoSpace}} performs \textcolor{moblue}{\textit{World Reconstruction}}, lifting world observations into a 3D Gaussian Splatting representation with outlier correction, 
supporting real-time rendering. 
Extensive experiments across benchmarks show that MoWorld-1.5 delivers strong performance while achieving lower deployment costs than both open-source and commercial methods.

\vspace{2mm}

\vspace{-10mm}

%% file: sections/1-introduction.tex
\begin{center}
  \centering
  \includegraphics[width=1.0\linewidth]{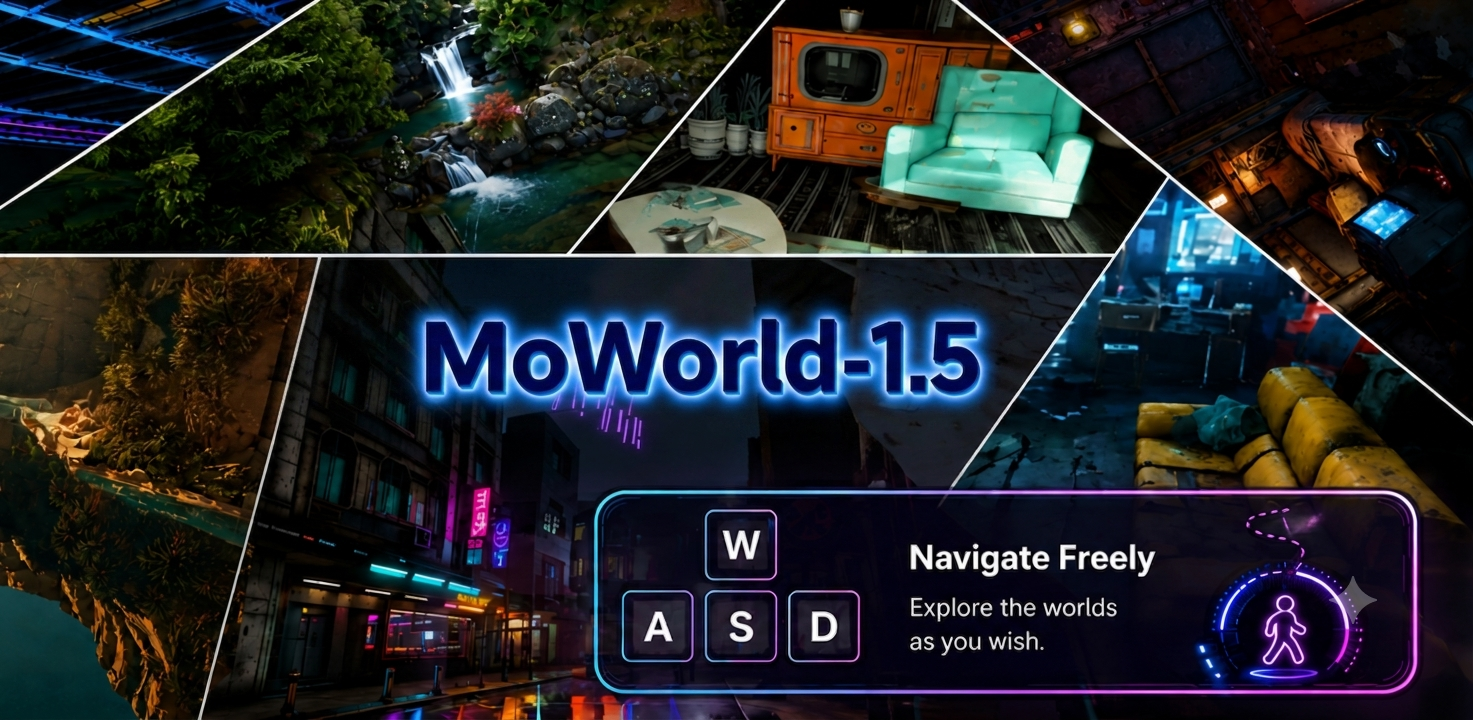}
    \smallskip
\end{center}

\section{Introduction}

Creating 3D scenes has long been a central problem in computer vision, computer graphics, and generative modeling. Traditional reconstruction pipelines typically begin with multi-view images or videos, from which camera poses and sparse structure are estimated~\cite{snavely2006photo,agarwal2009building,schonberger2016sfm}, and then recover scene geometry through multi-view matching, depth estimation, or explicit optimization~\cite{furukawa2010accurate,seitz2006comparison,schonberger2016mvs,yao2018mvsnet}. These methods yield stable results when input views are dense and the camera trajectory provides sufficient coverage of the target region~; however, they are fundamentally limited to content that has already been observed by real cameras. When the input is reduced to a single image, a few views, or a partial panorama, large portions of the scene remain unseen. Geometry-driven reconstruction therefore struggles to reliably infer wall continuations, occluded object backfaces, distant environments, and room-scale spatial layouts~\cite{dai2020sgnn,song2017ssc}. In short, traditional reconstruction excels at recovering the observed world but cannot synthesize the unobserved one.

In recent years, neural rendering~\cite{tewari2020state,tewari2022advances} and 3D Gaussian Splatting (3DGS)~\cite{kerbl20233d} have substantially advanced the rendering quality and efficiency of 3D representations. A wide range of methods optimize NeRF, mesh, or 3DGS from multi-view images, achieving high-fidelity novel view synthesis and real-time rendering~\cite{mildenhall2021nerf,barron2022mipnerf360,muller2022instant,shen2023flexicubes,huang20242dgs}. Nevertheless, these methods still rely on sufficiently dense and mutually consistent observations as optimization evidence. Given sparse inputs, inadequate view coverage, or target regions lying beyond all camera trajectories, the resulting representations often exhibit holes, floating artifacts, collapsed geometry, or stretched textures. A parallel line of work instead generates 3D content directly from text~\cite{poole2022dreamfusion,lin2023magic3d,wang2024prolificdreamer,shi2024mvdream}, single images~\cite{liu2023zero123,long2024wonder3d,hong2024lrm}, or panoramas~\cite{chen2022text2light,hollein2023text2room,chung2024luciddreamer,fridman2023scenescape}. While such generative approaches offer greater openness and support content extrapolation beyond observed regions, they cannot circumvent two fundamental challenges: the generated content must simultaneously achieve visual realism and multi-view geometric consistency, and users expect a navigable world that supports continuous exploration along arbitrary trajectories, rather than a collection of isolated views or disconnected local assets. These challenges are further amplified in large-scale scenes, where vast unobserved regions and long free-roaming trajectories become the norm rather than the exception.

Our prior work on generative world modeling, MoWorld~\cite{moxin2026moworld}, achieves high-FPS, action-conditioned interactive world modeling in an online video generation setting. While video-based models~\cite{ho2022video,blattmann2023svd,yang2025cogvideox,brooks2024sora} hold promise as a bridge between sparse inputs and complete 3D reconstruction—extrapolating content into unobserved regions—this video-native paradigm falls short of the demands of 3D world reconstruction~\cite{yu2024viewcrafter,gao2024cat3d,liu2024reconx,ren2025gen3c}. Lacking explicit 3D scene modeling, the visual evidence they produce guarantees geometric and appearance consistency only within a limited window of adjacent frames. Worse still, autoregressive and segment-wise generation schemes continually compound local errors, progressively distorting the scene's underlying geometry\cite{fifodiffusion,henschel2025streamingt2v,huang2025selfforcing,liu2026streamcachevggt,zang2026robust,zang20264dvggt,vggt-hd}. In short, world generation calls for a reconstruction-native pipeline that unifies high-quality content extrapolation with explicit spatial 3D anchoring, thereby rigorously enforcing long-term, continuous spatial and geometric consistency.

To this end, we propose MoWorld-1.5, a reconstruction-native world model that integrates generative priors with explicit 3D reconstruction to construct permanent, interactive, and simulation-ready 3D worlds, rather than merely producing visually plausible walkthrough videos. It unifies image expansion, scene understanding, camera trajectory planning, spatially consistent novel-view synthesis, and 3D Gaussian Splatting reconstruction around the shared objective of building coherent, optimizable 3D representations. Accordingly, MoWorld-1.5 is neither a pure video generation system nor a conventional 3D reconstruction method, but a framework that couples generative observation expansion with explicit spatial reconstruction. We provide both a multi-stage inference model and a single-stage, all-in-one feed-forward model. The multi-stage model makes the roles and interactions of the constituent capabilities explicit, providing a structured basis for designing and training the single-stage model, which integrates these capabilities into a unified forward pass. 

MoWorld-1.5 first instantiates world construction as an explicitly decoupled multi-stage workflow, in which each stage addresses a distinct aspect of the shared reconstruction objective. MoPano-360 expands the single-view input into a panorama, from which a coarse 3D point cloud establishes the initial world prior. Conditioned on this prior, MoLM interprets scene semantics and geometry, while MoNav uses the resulting representations to plan text-aligned, physically plausible camera trajectories. MoWorld then generates temporally continuous, spatially consistent observations along these trajectories, preserving observed structures while coherently expanding unseen regions; MoSpace reconstructs and refines these observations as a real-time-renderable 3D Gaussian Splatting scene. By explicitly separating prior construction, scene-aware planning, observation generation, and 3D reconstruction, this workflow makes their roles and dependencies tractable, helping ensure that generated observations remain geometrically grounded and suitable for stable 3D reconstruction. Building on this workflow, we further train a single-stage feed-forward model to implicitly capture the same process. The multi-stage model’s outputs provide intermediate supervision during training, guiding the single-stage model to internalize the workflow within a unified forward pass. This formulation retains the reconstruction-oriented design of the multi-stage model while enabling faster inference and lower deployment costs.

We systematically evaluate MoWorld-1.5 on multiple benchmarks. Experimental results show that MoWorld-1.5 achieves strong performance in novel-view generation quality, cross-view spatial consistency, and 3D scene reconstruction stability, reaching state-of-the-art performance among open-source methods. More importantly, these results demonstrate that treating video generation as an observation expansion mechanism, taking spatial reconstruction as the final optimization objective, and coordinating the whole process through structured stages form an effective path toward building navigable 3D worlds.

%% file: sections/2-MoPano-360-gen.tex

\begin{figure*}[t]
  \centering
  \includegraphics[width=\linewidth]{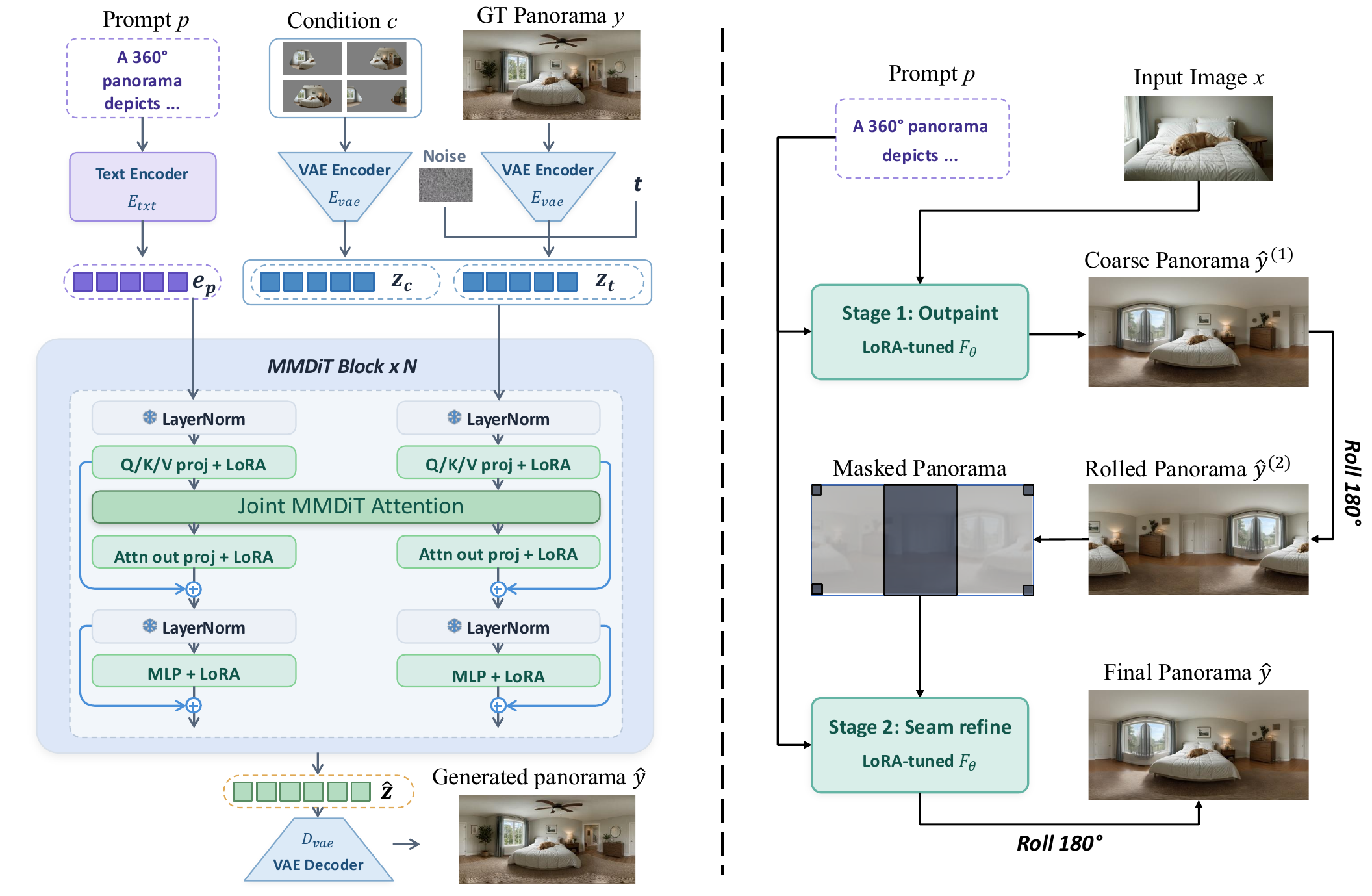}
  \caption{Overview of MoPano-360. Left: training is formulated as prompt-guided masked equirectangular completion, with the observed canvas anchoring appearance and the text prompt guiding the unobserved surroundings. Right: two-stage inference first outpaints a coarse panorama, then re-synthesizes the wrap-around region via rolling and masking to close the seam.}
  \label{fig:mopano}
\end{figure*}

\section{MoPano-360: World Prior Initialization}

The construction of a world prior---a coarse 3D representation grounded in observed geometry---constitutes the foundational stage of the proposed framework. MoPano-360 establishes this prior through a two-stage pipeline. First, a diffusion-based model expands the single-view input into a semantically coherent $360^\circ\times180^\circ$ panorama, capitalizing on mature generative backbones and scalable training paradigms in the 2D image domain~\cite{rombach2022ldm,podell2024sdxl,esser2024sd3}. Second, a geometry-aware reconstruction module lifts the panoramic projection into a coarse 3D point cloud, providing spatially consistent initialization and geometric constraints for downstream trajectory planning, novel-view synthesis, and spatial reconstruction~\cite{wallingford2024image2scene,yu2025wonderworld,liang2025wonderland,wang2024dvd360}. This panoramic intermediate is essential: its full spherical field of view captures the complete environmental context in a unified 2D projection, thereby bridging the gap between limited-view input and global 3D understanding.

\subsection{Panorama Generation}

\subsubsection{Overview}
MoPano-360 generates a semantically coherent and physically plausible panorama from a single image, conditioned on a text prompt. The design centers on two core principles. (1) Formulating panorama generation as masked equirectangular completion enables implicit learning of the single-view-to-panorama mapping without explicit geometric priors or camera metadata. (2) Constructing a closed-loop generation workflow eliminates discontinuity at the azimuthal seam. The complete architecture is illustrated in Fig.~\ref{fig:mopano}.

\subsubsection{Training}
For data collection, we curate a large-scale dataset of pristine panoramas paired with scene-descriptive captions, which serves as the foundation for training. Following the masked completion paradigm, each pristine panorama is randomly masked with neutral gray, yielding a partially visible canvas, while the paired caption is encoded and aligned into the shared multimodal space to guide the generation. The pristine panorama serves as the supervision target.

We adopt the multi-modal diffusion transformer (MMDiT)~\cite{esser2024sd3}  architecture and perform latent-space mask completion
under the flow matching paradigm~\cite{lipman2023flow,liu2023rectified}. Specifically, the frozen encoders maps the
masked canvas image to a condition vector $Z_c$, the text caption is encoded
into a prompt embedding $e_p$, and the pristine target image is encoded as
$Z_y$. The model is trained to predict the velocity field that transports a
Gaussian prior toward the target latent, supervised by the following $L_2$
objective:
\begin{equation}
\begin{aligned}
    \mathcal{L}_{\mathrm{FM}} &= \mathbb{E}_{(Z_y, Z_c, e_p) \sim q_{\mathrm{data}},\; \epsilon \sim \mathcal{N}(0, I),\; t \sim \mathcal{U}(0,1)}
    \left\| F_{\theta}(Z_t, t, Z_c, e_p) - (\epsilon - Z_y) \right\|^2, \\
    Z_t &= (1-t)\, Z_y + t\, \epsilon,
\end{aligned}
\label{eq:fm_loss}
\end{equation}
where $\epsilon \sim \mathcal{N}(0, I)$ denotes sampled Gaussian noise, $t$ is
a timestep uniformly sampled from $\mathcal{U}(0, 1)$, and the triplet
$(Z_y, Z_c, e_p)$ is drawn from the training data distribution
$q_{\mathrm{data}}$.

\subsubsection{Inference}
The equirectangular wrap-around seam and polar regions, both farthest from
the conditioning area, are weakly constrained and prone to visible
discontinuities. To address this, we design a two-pass inference procedure
with the shared backbone $F_{\theta}$. In the first pass, the input image is
placed at the center of an equirectangular canvas, and the model performs
outpainting to generate a coarse $360^{\circ}$ panorama $\hat{y}^{(1)}$. In
the second pass, $\hat{y}^{(1)}$ is circularly rolled by $180^{\circ}$, which
relocates the seam to the image center and the polar regions to the four
corners; these regions are then masked and regenerated by the same backbone,
and rolling the result back yields the final seamless panorama $\hat{y}$.
This formulation resolves the discontinuities through learned completion,
avoiding suboptimal hand-crafted operations such as circular padding, pixel
blending, or Poisson fusion.

%% file: sections/2-MoPano-360-recons.tex
\providecommand{\Ipano}{\mathbf{I}_{\mathrm{pano}}}
\providecommand{\Ipers}{\mathbf{I}^{\mathrm{pers}}_i}
\providecommand{\rayiu}{\mathbf{r}_{i,u}}
\providecommand{\dlocal}{\hat{\mathbf{d}}_i}
\providecommand{\dlocalu}{\hat{d}_{i,u}}
\providecommand{\alphaiu}{\alpha_{i,u}}
\providecommand{\rhohat}{\hat{\rho}_{i,u}}
\providecommand{\rhotilde}{\tilde{\rho}_{i,u}}
\providecommand{\scalei}{s_i}
\providecommand{\biasi}{b_i(u)}
\providecommand{\Dfield}{D_{\theta}}
\providecommand{\Dpano}{\mathbf{D}_{\mathrm{pano}}}
\providecommand{\rayuv}{\mathbf{r}_{u,v}}
\providecommand{\xuv}{\mathbf{x}_{u,v}}
\providecommand{\cuv}{\mathbf{c}_{u,v}}
\providecommand{\Pcloud}{\mathcal{P}}

\begin{figure}[t]
    \centering
    \includegraphics[width=\linewidth]{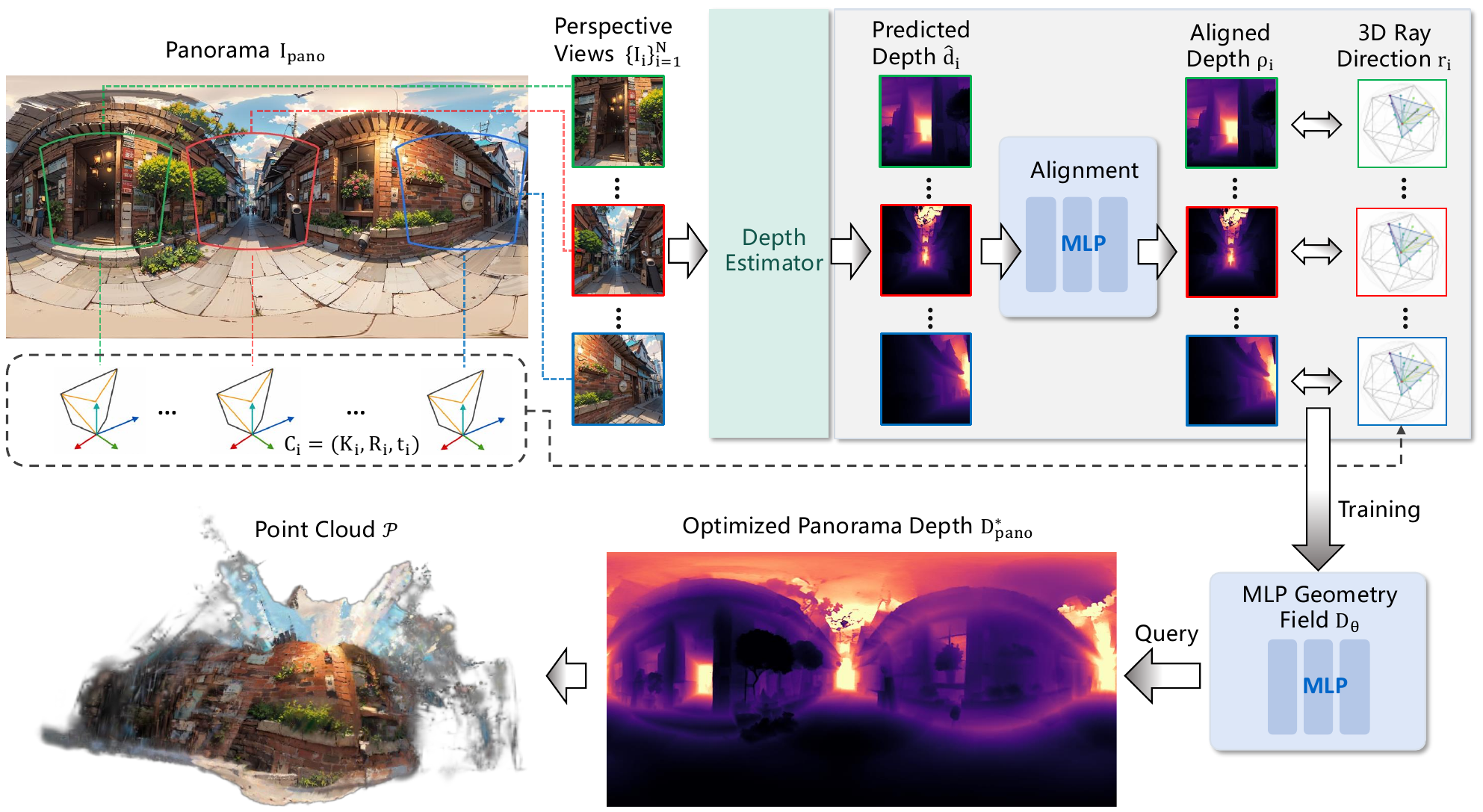}
    \caption{Overview of the panoramic-to-point-cloud reconstruction pipeline. Given an input panorama, we place N  virtual cameras on the unit sphere via icosahedron-based tangent-plane sampling and project $\{I_i\}_{i=1}^{N}$ perspective tangent images, computing per-pixel 3D ray directions. Depth estimator is then employed to captures cross-view geometric correlations, with a DPT-based head predicting depth maps for all local views. These ray direction–depth pairs supervise an MLP geometry field $\Dfield$ that leverages spherical continuity to extrapolate sparse local observations into a globally consistent panoramic depth map. The resulting depth map is then back-projected to reconstruct a colored 3D point cloud.}
    \label{fig:mopano_360_recons}
\end{figure}

\newpage
\subsection{Panorama Reconstruction}

\subsubsection{Overview}
A single panorama captures the full $360^\circ$ field of view, providing rich scene appearance information that implicitly encoding comprehensive spatial cues. Extracting an explicit 3D world prior from this projection is therefore essential to the MoWorld-1.5 pipeline.

As an equirectangular RGB image, the panorama suffers from severe spherical distortion, making it challenging to directly reconstruct 3D point cloud. Inspired by previous research~\cite{dreamscene360,DA3,DAP}, depth estimation bridges the panoramic projection to the 3D space. Specifically, an MLP geometry field is fitted per panoramic view to learn a continuous mapping from 3D ray directions to depth values. The estimated depth is subsequently fused with the corresponding RGB via spherical back-projection, yielding a colored 3D point cloud. The overall pipeline is illustrated in Fig.~\ref{fig:mopano_360_recons}.

\subsubsection{Perspective View Sampling and Depth Estimation}

Following the tangent-image paradigm, we sample N virtual cameras on the unit sphere via icosahedron-based tangent-plane projection~\cite{360monodepth}. Each camera $C_i = (K_i,R_i,t_i)$  is placed at the sphere center with its optical axis aligned to the i-th tangent face normal, covering a local FoV. The panorama is re-projected onto these planes to yield N low-distortion perspective images $\{I_i\}_{i=1}^{N}$.

For each pixel u in the i-th perspective view, its corresponding 3D ray direction $\rayiu$ in the world coordinate system is computed from the virtual camera intrinsics and extrinsics. This establishes a dense correspondence among panorama pixels, perspective pixels, and spherical rays. In contrast to DreamScene360~\cite{dreamscene360}, which estimates local depth maps independently with a monocular model, the multi-view architecture actively captures geometric correlations across all tangent images, producing more accurate local depth maps $\hat{d}_i$.

\subsubsection{MLP Geometry Field}
Based on standard perspective projection, the perspective depth $\dlocalu$ is first converted to the distance along the ray via a geometric factor $\alpha_{i,u}$ determined by the virtual camera intrinsics. A learnable per-view scale $s_{i}$ and local bias $b_{i,u}$ are then applied to align these local depth estimates into a unified panoramic depth space:

\begin{equation}
\rho_{i,u} = s_i \alpha_{i,u} \dlocalu + b_{i,u}.
\end{equation}

These ray direction-depth pairs ($\rayiu$,$\rho_{i,u}$) from all sampled views supervise an MLP geometry field $\Dfield(\mathbf{r})$, which learns a continuous mapping from 3D ray directions to scene distances. Benefiting from the spatial continuity of ray directions on the spherical domain, the field extrapolates from sampled directions to the full panorama. The optimization objective is:

\begin{equation}
    \mathcal{L}_{\mathrm{geo}}
    =
    \left\|
    \Dfield(\rayiu)
    -
    \rho_{i,u}
    \right\|_1 .
\end{equation}

The panoramic depth map is then obtained by querying the field at all panorama pixel directions $r_{u,v}$:

\begin{equation}
\Dpano(u,v) = \Dfield(\mathbf{r}_{u,v}) .
\end{equation}

Compared with stitching independent local depth maps, this continuous field yields a globally consistent and spatially smooth panoramic depth estimation.

\subsubsection{Spherical Back-projection to Point Cloud}
Given panoramic depth $\Dpano$ , each pixel (u,v)  is back-projected to 3D via the spherical camera model:

\begin{equation}
\xuv = \rayuv \Dpano(u,v),
\end{equation}

with color $\cuv=\Ipano(u,v)$ inherited from the panorama. These constitute the colored point cloud:

\begin{equation}
\Pcloud = {(\xuv, \cuv)}.
\end{equation}

$\Pcloud$  lifts the panorama's latent spatial structure into an explicit 3D representation, fusing appearance from $\Ipano$ with geometry from $\Dpano$. It establishes the geometric foundation for trajectory planning in MoNav and video generation in MoWorld, ensuring that videos synthesized within the given world prior remain scene-consistent and physically plausible.

%% file: sections/3-MoLM-vlm.tex
\providecommand{\Ihist}{\tilde{\mathbf{I}}_{1:t}}
\providecommand{\Tinst}{\mathbf{q}}
\providecommand{\Cpose}{\mathbf{C}_{t}}
\providecommand{\Dmap}{\mathbf{D}_{t}}
\providecommand{\Pcloud}{\mathcal{P}_{t}}
\providecommand{\Gpix}{\mathbf{g}_{t}^{\mathrm{pix}}}
\providecommand{\Yans}{\mathbf{y}_{t}}

\section{MoLM: World Interpretation}

\begin{figure}[t]
    \centering
    \includegraphics[width=\linewidth]{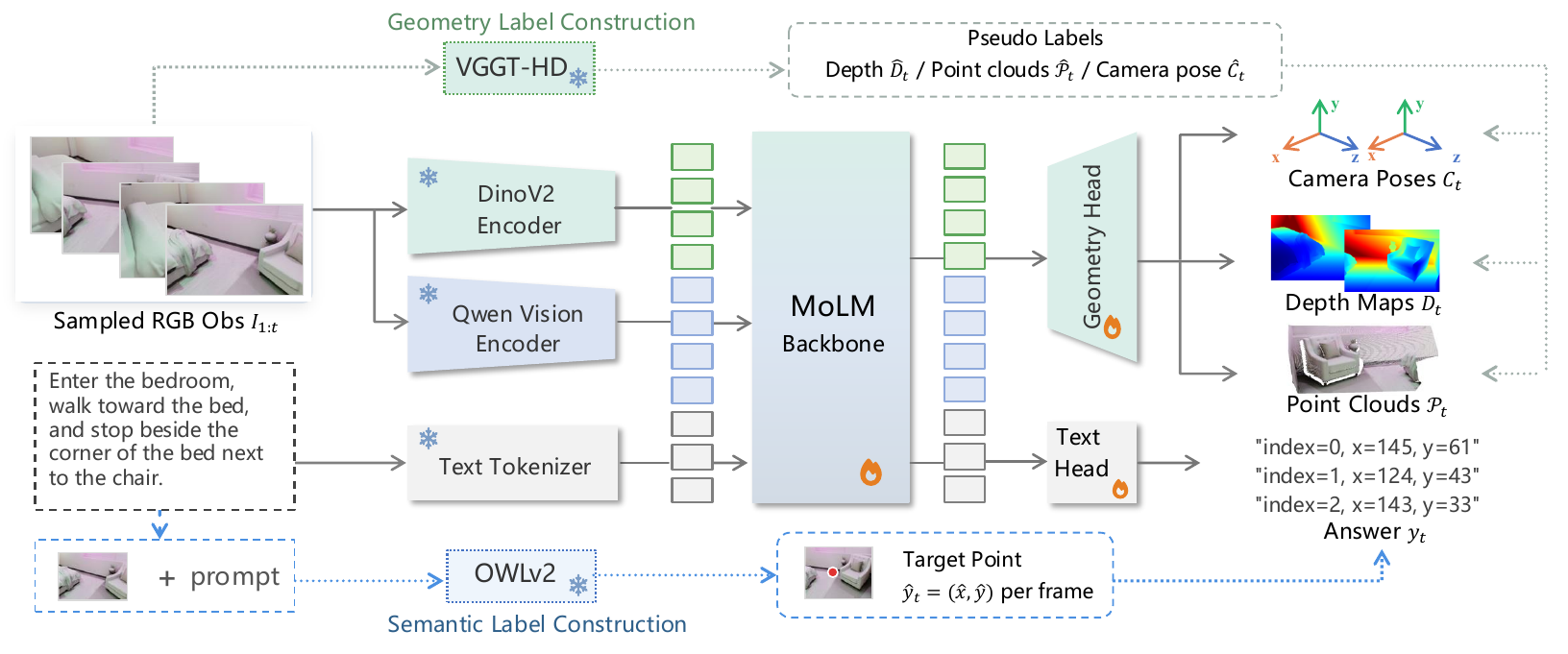}
    \caption{\textbf{Overview of MoLM}. Built upon the VLM paradigm, the architecture disentangles spatial geometric perception and multimodal semantic understanding through dual vision pathways (DinoV2 and Qwen Vision) interacting within a shared self-attention space. Geometry heads enforce 3D reasoning via point cloud reconstruction, depth estimation, and camera pose estimation, while a text decoder grounds textual prompts in per-frame spatial coordinates to align representations with downstream trajectory planning.}
    \label{fig:geometry_vlm}
\end{figure}

\subsection{Overview}

This section presents MoLM, a geometry vision-language model trained for spatial geometric understanding to support downstream trajectory planning in MoNav. Such planning requires comprehending spatial layouts and aligning textual descriptions with corresponding spatial targets. To this end, two complementary supervisory tasks are designed to enable 3D geometric reasoning from visual observations and language-conditioned spatial target localization. The first draws upon VGGT-HD~\cite{vggt-hd} and G$^2$VLM~\cite{g2vlm}, enforcing explicit geometric supervision through point cloud reconstruction, depth estimation, and camera pose estimation. The second, grounds textual prompts in spatial coordinates for target point localization.

\subsection{Multimodal Architecture}

The multimodal architecture of MoLM inherits the design paradigm of G$^2$VLM, explicitly disentangling representation learning into spatial geometric perception and multimodal semantic understanding. As illustrated in Fig.~\ref{fig:geometry_vlm}, the DinoV2~\cite{dinov2} pathway serves as the spatial geometry expert, while the Qwen Vision~\cite{qwen2vl} pathway operates as the multimodal understanding expert, with both interacting within a shared self-attention space.

Spatial geometric understanding is supervised via Geometry Heads that predict camera poses, local point clouds, global point clouds, and depth maps. The composite geometric loss $\mathcal{L}_{\text{geo}}$ is formulated as follows: 

\begin{equation}
    \mathcal{L}_{\mathrm{geo}}
    =
        0.5\mathcal{L}_{\mathrm{depth}}
        + \mathcal{L}_{\mathrm{local}}
        + \mathcal{L}_{\mathrm{global}}
        + 0.2\mathcal{L}_{\mathrm{cam}}.
\end{equation}

Specifically, $\mathcal{L}_{\text{depth}}$ governs depth map estimation, $\mathcal{L}_{\text{local}}$ and $\mathcal{L}_{\text{global}}$ regulate local and global point cloud reconstruction, respectively, and $\mathcal{L}_{\text{cam}}$ supervises camera pose estimation.

To further align MoLM with the downstream trajectory planner MoNav, a text decoder is introduced to predict per-frame target-point coordinates $\{\mathbf{y}^t\}_{t=1}^{T}$ under dual supervision: a classification term on discretized spatial bins and a regression term on continuous coordinates:

\begin{equation}
    \mathcal{L}_{\mathrm{goal}} = \frac{1}{T}\sum_{t=1}^{T} \Bigl( 0.1 \cdot \mathrm{CE}\bigl(\hat{\mathbf{y}}^{t}_{\mathrm{bin}},\, \mathbf{y}^{t}_{\mathrm{bin}}\bigr) + \bigl\|\hat{\mathbf{y}}^{t} - \mathbf{y}^{t}\bigr\|_{1} \Bigr),
\end{equation}

where $T$ denotes the input sequence length; $\hat{\mathbf{y}}^{t}_{\mathrm{bin}}$ and $\mathbf{y}^{t}_{\mathrm{bin}}$ are the predicted and ground-truth discrete spatial tokens, and $\hat{\mathbf{y}}^{t}$ and $\mathbf{y}^{t}$ denote the corresponding continuous coordinates.

\subsection{Training Data Construction}
Training data is constructed from InternData-N1~\cite{internvla-n1}. Historical observations are temporally subsampled at a stride of $4$, yielding an input sequence of $8$ frames. Pixel-goal labels are generated via open-vocabulary detection: for each instruction, OWLv2~\cite{owlv2} is applied to every frame to localize the object category described in the text, and the center of the highest-confidence bounding box is adopted as the target point.

Geometric supervision is obtained by running VGGT-HD on the RGB observations, producing pseudo-ground-truth depth, camera poses, intrinsics, and local and global point maps. The sensor depth and camera parameters from InternData-N1 are preserved for scale alignment and label auditing.

\subsection{Limitations}

The efficacy of this pipeline hinges critically on the fidelity of target point annotations and spatial geometric labels. In scenarios where target points are occluded or annotation distributions exhibit positional bias toward fixed locations, the model is susceptible to overfitting spurious coordinate distributions. Accordingly, label auditing, projection strategy verification, and prior-based evaluation are incorporated to ascertain whether model predictions surpass random baseline performance.

%% file: sections/4-MoNav-vlm.tex
\section{MoNav: World Navigation}

\newcommand{\Pscene}{\mathcal{P}}
\newcommand{\Icurrent}{\mathcal{I}_{\mathrm{c}}}
\newcommand{\Ireal}{\mathcal{I}_{\mathrm{r}}}

\subsection{Overview}

The world reconstruction of MoWorld-1.5 relies on a camera-roaming frame sequence that covers most regions of the given world, so as to recover fine-grained details such as the sides and backs of individual structures. To this end, we propose MoNav, which, guided by instruction, generates camera-roaming trajectories with high viewpoint coverage together with the corresponding rendered sequences.

Specifically, MoNav formulates camera-trajectory planning as a proxy task of target-point localization and navigation. After each navigation step, MoNav renders the camera action within the point cloud to obtain feedback on the scene geometry, thereby ensuring that the roaming trajectory is aligned with the scene geometry and physically plausible. Once the complete trajectory is obtained, we further introduce a spin-trajectory augmentation scheme to extend the world-view coverage of the roaming camera, overcoming the limitation that the camera in navigation tasks invariably faces the target point.

\begin{figure}[!tbp]
    \centering
    \includegraphics[width=\linewidth]{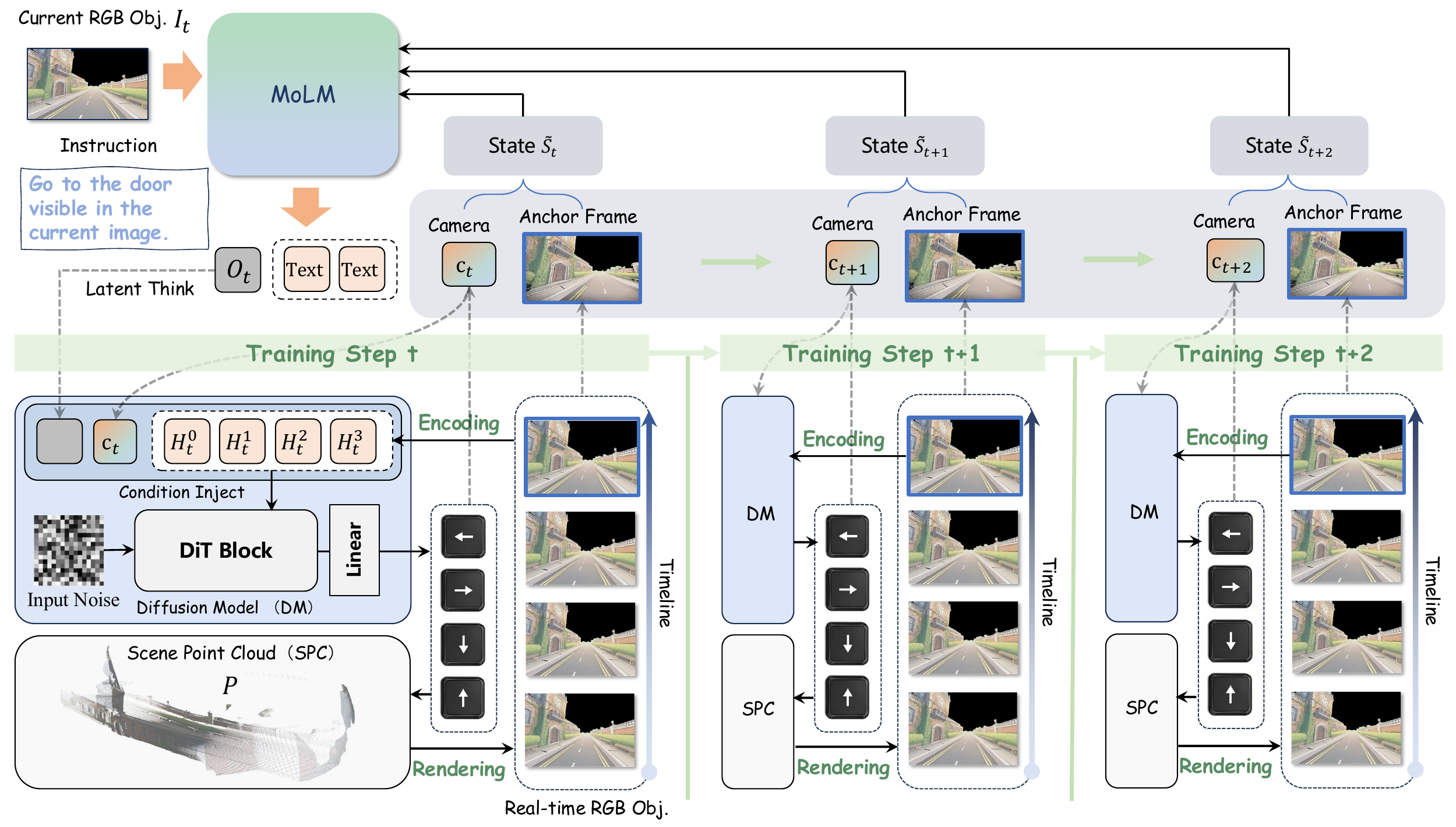}    \caption{\textbf{Instruction-guided trajectory planning.} Given a rendered point-cloud scene, our framework enables instruction-following trajectory planning. The MoLM is responsible for scene understanding and text grounding, while the diffusion policy generates high-frequency camera actions based on environmental feedback.}
    \label{fig:pieline_nav_vlm}
\end{figure}

\subsection{Trajectory Planning}
Our framework establishes an online closed-loop strategy of "instruction-and-scene reasoning → action planning → next-step state-space rendering" to support instruction-guided camera-roaming trajectory planning. As illustrated in Fig.~\ref{fig:pieline_nav_vlm}, given the current observation $I_t$, we first employ MoLM for multimodal alignment and understanding, extracting latent representations that serve as a condition encoding high-level reasoning semantics. In this process, MoLM perceives all previously localized target points within a history window, together with their corresponding semantic masks, thereby localizing the target point in the current frame and producing the latent plan vector $O_t$. 

Then, inspired by NavDP~\cite{navdp}, a diffusion policy is leveraged to produce executable action sequences for future camera control, conditioned on the $O_t$, the rendered history sequence $\{H_t^k\}_{k=0}^{K}$, and the camera state $c_t$. After each prediction step, the resulting action sequence is reprojected onto the updated camera pose, and the corresponding novel observations are rendered to provide environmental feedback for the next step. Following the above procedure, MoNav generates the camera-roaming trajectory online in a step-wise manner, using environmental feedback to maintain alignment with scene geometry and instruction semantics. To further improve viewpoint coverage and perspective diversity, our spin-trajectory formulation augments the planned source-camera trajectory with a parameterized local spherical sweep. This augmentation incorporates path planning and collision detection in the reconstructed point-cloud space, adapting the local sweep to the surrounding geometry while avoiding collisions with scene structures. The resulting trajectory combines scene-aware roaming with locally expanded viewing directions, enabling broader visual exploration while maintaining geometric feasibility.

%% file: sections/5-MoWorld.tex
\section{MoWorld: World Generation}

\subsection{Overview}
Our video generation module builds upon our previously proposed MoWorld~\cite{moxin2026moworld}, a camera-controllable world model for long-horizon interactive scene exploration. Through geometry-aware pre-training and explicit camera conditioning, MoWorld generates high-fidelity novel views along prescribed trajectories. History-aware autoregressive generation strengthens temporal continuity and scene consistency, while few-step distillation enables efficient interactive inference. These capabilities make MoWorld a strong pre-trained backbone for our trajectory-aligned, reconstruction-oriented video completion task.

To further anchor this generative capability to explicit world geometry, we render observations from the world prior initialized by MoPano-360 along the camera trajectory planned by MoLM and MoNav. Compared with video generation conditioned solely on 2D images, this geometry-anchored formulation offers two notable advantages. First, the persistent world prior provides a stable spatial reference for long-horizon generation, mitigating world-memory confusion and promoting temporal continuity and scene consistency. Second, rendering camera motion within a static point-cloud world provides observations in which visual changes arise from viewpoint variation rather than scene dynamics. These observations serve as a static geometric reference for subsequent generation, helping suppress unintended object motion that could otherwise exacerbate reconstruction artifacts and geometric distortions.

Owing to the sparsity of the initialized point-cloud world prior, the rendered observations remain incomplete in unobserved regions. We therefore formulate video generation as trajectory-aligned multi-frame video inpainting and construct a dedicated data pipeline to fine-tune MoWorld for this task. Conditioned on the incomplete renderings, the model completes missing content while preserving the geometric evidence provided by the world prior. Formally, given an incomplete video $\tilde{\mathbf{x}}_{1:T}$, a text prompt $p$, the corresponding validity mask $\mathbf{m}_{1:T}$, and the camera trajectory $\tau$, the model generates a complete video $\hat{\mathbf{x}}_{1:T}$:
\begin{equation}
    \hat{\mathbf{x}}_{1:T}
    =
    G_{\Theta^{\star}}
    (\tilde{\mathbf{x}}_{1:T},\mathbf{m}_{1:T},\tau,p),
\end{equation},
where $G_{\Theta^{\star}}$  denotes the fine-tuned MoWorld.

\begin{figure}[!t]
    \centering
    \includegraphics[width=0.94\linewidth]{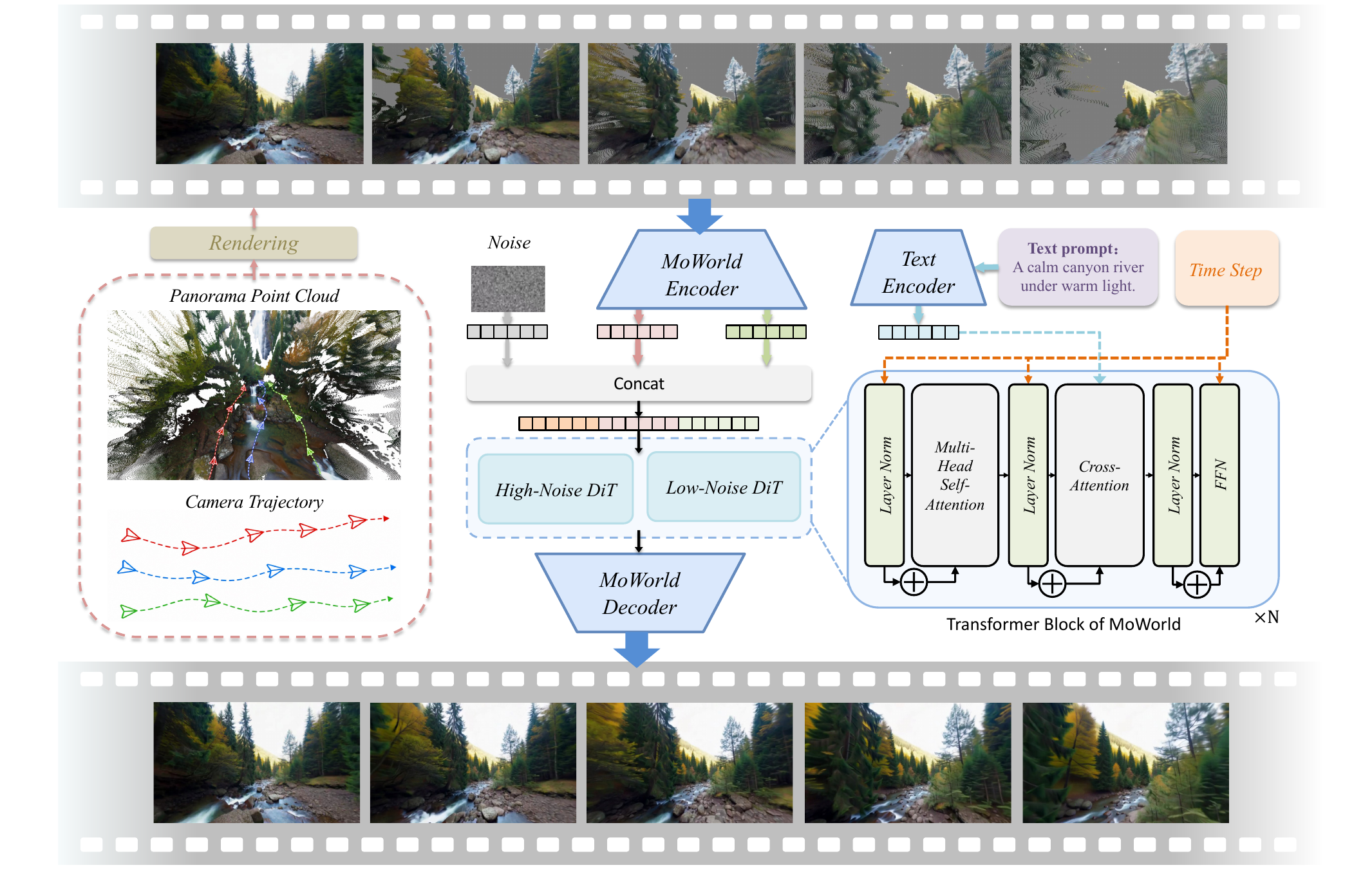}
    \caption{\textbf{Multi-frame conditional video generation based on MoWorld.} The model inherits the camera-control pathway and video generation backbone of pretrained MoWorld. An extended encoder receives the entire point-cloud rendering sequence and its masks, while the output-side VAE decodes the completed video.}
    \label{fig:moworld_overview}
\end{figure}

\subsection{Multi-Frame Conditional Network Based on MoWorld}

Fig.~\ref{fig:moworld_overview} illustrates the overall network architecture. The original MoWorld is a video diffusion model that already supports text conditioning and explicit camera control. We retain its camera-control pathway, text encoder, timestep conditioning, and high-noise and low-noise DiT backbones, while extending its visual conditioning to the entire incomplete video and its corresponding validity masks.

Specifically, a multi-frame conditional encoder $E_{\phi}$ jointly processes $\tilde{\mathbf{x}}_{1:T}$ and $\mathbf{m}_{1:T}$ to extract cross-frame conditional features:
\begin{equation}
    \mathbf{c}_{\mathrm{mul}}
    =
    E_{\phi}
    (\tilde{\mathbf{x}}_{1:T},\mathbf{m}_{1:T}).
\end{equation}
Then, the features are fused with the noisy video latent and passed to the MoWorld generation backbone together with the text condition, diffusion timestep, and camera-control signal. The output-side VAE $D_{\psi}^{\mathrm{VAE}}$ then decodes the generated representation into a complete video:
\begin{equation}
    \hat{\mathbf{x}}_{1:T}
    =
    D_{\psi}^{\mathrm{VAE}}
    \left(
    F_{\theta_{\mathrm{MW}}}
    (\mathbf{z}_t,\mathbf{c}_{\mathrm{mul}},p,\tau,t)
    \right),
\end{equation}
where $F_{\theta_{\mathrm{MW}}}$ denotes the generation backbone inherited from pretrained MoWorld, and $\mathbf{z}_t$ is the noisy video latent at timestep $t$.

The three forms of conditioning play complementary roles. The camera trajectory specifies the camera motion and the target viewpoint of each frame. The rendered video and its masks indicate which scene content has been reliably observed. The text condition and the pretrained video prior enable semantically plausible generation in large missing regions. Together, these conditioning signals allow observed information to propagate across frames, reducing flickering, texture drift, and structural discontinuities under camera motion.

\subsection{Fine-Tuning from Pretrained MoWorld}

During training, we use the tuples $\left(\tilde{\mathbf{x}}_{1:T},\mathbf{m}_{1:T},\mathbf{x}_{1:T},\tau,p\right)$ constructed in Sec.~5.2 and initialize the model from the pretrained MoWorld. We freeze the entire MoWorld generation backbone, including the camera-control module, text-conditioning module, high-noise DiT, and low-noise DiT. Only the parameters $\phi$ of the multi-frame conditional encoder and the output-side VAE parameters $\psi$ are updated. The training objective is formulated as:
\begin{equation}
    \min_{\phi,\psi}
    \mathbb{E}
    \left[
    \mathcal{L}_{\mathrm{MW}}
    \left(
    G_{\theta_{\mathrm{MW}},\phi,\psi}
    (\tilde{\mathbf{x}}_{1:T},\mathbf{m}_{1:T},p,\tau),
    \mathbf{x}_{1:T}
    \right)
    \right],
    \qquad
    \theta_{\mathrm{MW}}\ \text{fixed},
\end{equation}
where $\mathcal{L}_{\mathrm{MW}}$ denotes the original video generation objective of MoWorld. This strategy preserves the camera-control capability and video prior of the foundation model, while directing adaptation toward multi-frame feature modeling and the inpainting of missing regions.


%% file: sections/6-MoSpace-recons.tex
\begin{figure}[!tbp]
    \centering
    \includegraphics[width=\linewidth]{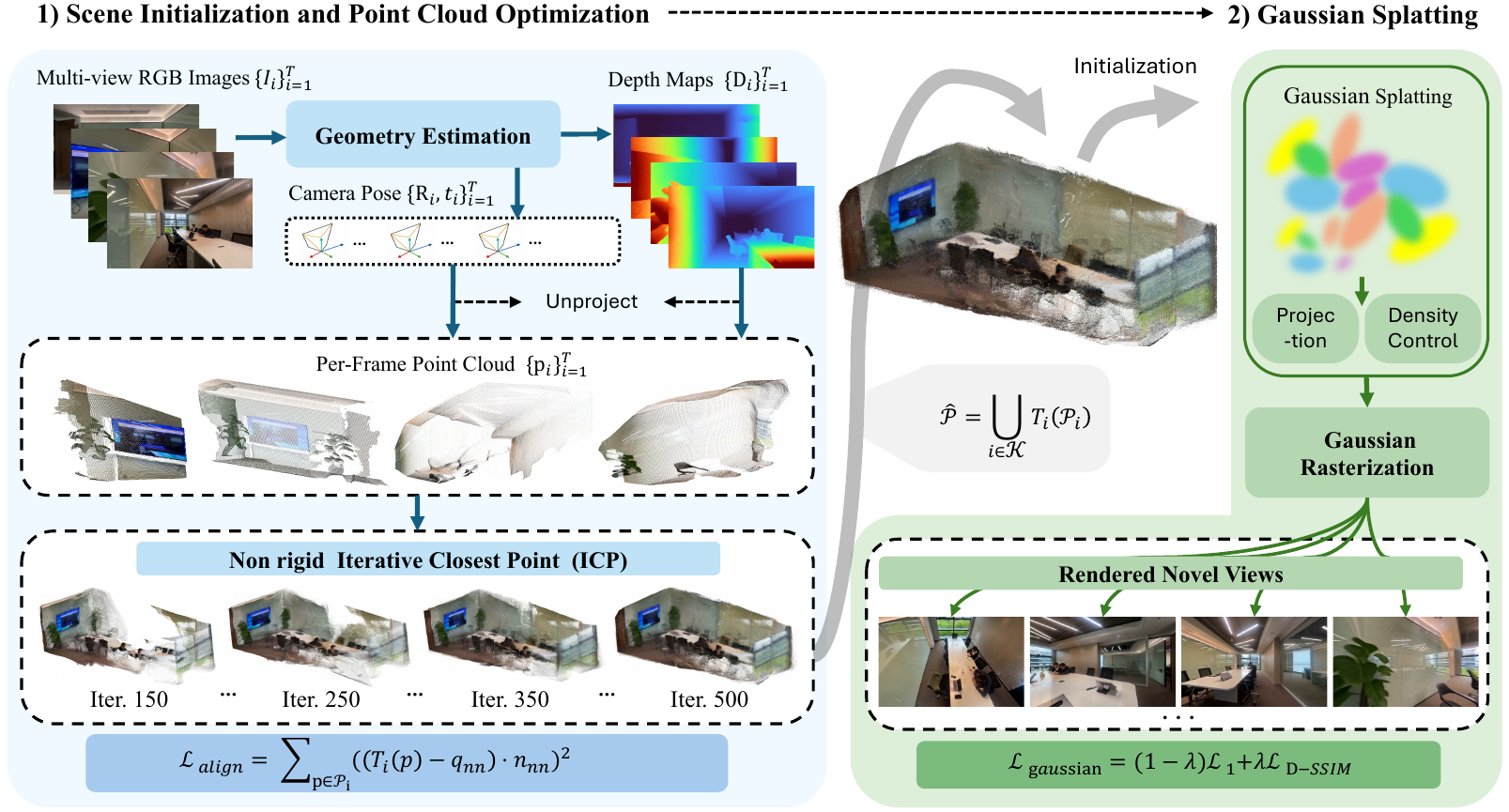}
    \caption{\textbf{Pipeline of Gaussian reconstruction.} Given multi-frame observations, we predict per-frame depth and camera poses, back-projecting them into point clouds. These point clouds are progressively aligned to a canonical spatial model via non-rigid ICP, driven solely by a point-to-plane loss. The fused point cloud $\hat{\mathcal{P}}$, together with camera poses $\{R_i, t_i\}$ and RGB images $\{I_i\}$, initializes and supervises 3D Gaussian Splatting.}
    \label{fig:pieline_mospace_recons}
\end{figure}

\section{World Reconstruction: MoSpace}

\subsection{Gaussian Reconstruction}
\subsubsection{Overview}
Prior works that reconstruct 3D space from multi-view spatial relationships typically rely on Structure-from-Motion (SfM)~\cite{snavely2006photo,agarwal2011building,schonberger2016structure}. However, structure-from-motion (SfM) assumes a rigid scene and relies on cross-view feature correspondences. These assumptions break down on generated multi-frame sequences, where the same object may vary in position, scale, or shape across frames, leading to degraded reconstruction quality. To accommodate such non-rigid and highly variable multi-frame inputs, we instead perform multi-frame structural alignment directly in point-cloud space using non-rigid Iterative Closest Point (ICP)~\cite{besl1992method,chen1992object,zhang1994iterative,amberg2007optimal,li2008global,myronenko2010point}, unifying all frames into a canonical coordinate system. This yields a globally consistent point cloud representation, which serves as a well-initialized 3D representation for subsequent 3D Gaussian Splatting (3DGS)~\cite{kerbl20233d,yu2024mip,wu20244d}  reconstruction.

Overall, MoSpace decompose 3D reconstruction into geometric stages. Per-frame depth and extrinsics are predicted via a geometry model~\cite{vggt,vggt-omega} and back-projected into a point cloud $\{p_i\}_{i=1}^T$. Then, the sequence is subsampled at fixed stride to suppress redundancy from adjacent views, and non-rigid ICP progressively aligns keyframe point clouds to a unified spatial model. Finally, the fused point cloud  $\hat{\mathcal{P}}$, poses $\{R_i, t_i\}_{i=1}^T$, and RGB images $\{I_i\}_{i=1}^T$ initialize and supervise the 3DGS representation. Notably, our alignment objective is purely geometric, driven by a point-to-plane loss without any cross-frame feature matching, and is therefore immune to the matching errors and outliers that often corrupt feature-based registration. Geometric conflicts across views are therefore resolved prior to Gaussian reconstruction. In contrast, training 3DGS directly on inconsistent frames forces the photometric loss to absorb geometric misalignment, which manifests as blurred or duplicated Gaussians. By decoupling geometric alignment from appearance fitting, our approach yields a more stable and sharper Gaussian representation. The complete workflow of the proposed method is shown in Fig.~\ref{fig:pieline_mospace_recons}.

\subsubsection{Geometry Estimation and Point-cloud Reconstruction}

For each frame $I_i$, we use DA3~\cite{DA3} to predict its depth map $D_i$ and camera extrinsics $[R_i, t_i]$. Following the standard convention where $[R_i, t_i]$ denotes the world-to-camera transformation, for each pixel $u=(x,y)$, its 3D point in the world coordinate frame can be obtained by back-projection with the camera intrinsics $K$ and the inverse extrinsics:

\begin{equation}
p_i^{\mathrm{cam}}(u) = K^{-1} [x, y, 1]^{\top} \cdot D_i(u)
\end{equation}

\begin{equation}
p_i(u) = R_i^{\top} \bigl( p_i^{\mathrm{cam}}(u) - t_i \bigr)
\end{equation}

yielding the point cloud of each frame $\mathcal{P}_i = \{p_i(u)\}$.

However, the scenes reconstructed from multi-frame observations are not acquired through rigorous scanning; consequently, certain regions fail to align naturally in space across frames, which precludes directly fusing the per-frame point clouds into a single coordinate system. To address this issue, we introduce a non-rigid alignment step that maps the point cloud of each frame into a unified canonical space while permitting local deformations.

Since point clouds from adjacent frames contain redundant observations, we sample keyframes $\mathcal{K}$ at a fixed stride $s$ prior to alignment and fusion:

\begin{equation}
\mathcal{K} = \{\, 1,\ 1+s,\ 1+2s,\ \dots \,\}
\end{equation}

The sampling stride $s$ is set according to the rate of viewpoint change in the video. Although non-keyframes are excluded from point cloud alignment and fusion, their viewpoints are still exploited through the photometric supervision in the 3DGS stage.

During alignment, we apply a learnable point-wise non-rigid deformation field $F_{\theta_i}$ specific to keyframe $i$ to model local geometric deviations, followed by a frame-level global rigid correction $[R_i^g,t_i^g]$~\cite{newcombe2015dynamicfusion, bozic2021neural}:

\begin{equation}
T_i(p) = R_i^{g}\, F_{\theta_i}(p) + t_i^{g}
\end{equation}

where $F_{\theta_i}$ denotes the non-rigid deformation function for frame $i$. Alignment proceeds incrementally in a frame-to-model manner: we traverse the keyframes in $\mathcal{K}$ in temporal order and progressively register each incoming point cloud into a unified canonical model~\cite{dai2017bundlefusion, keetha2024splattam}. For keyframe $i$, we optimize the point-to-plane ICP alignment loss~\cite{yao2024spare, jung2025preconditioned}:

\begin{equation}
\mathcal{L}_{\mathrm{align},i} = \sum_{p \in \mathcal{P}_i} \left( (T_i(p) - q_{\mathrm{nn}}) \cdot n_{\mathrm{nn}} \right)^2
\end{equation}

where $q_{\mathrm{nn}}$ and $n_{\mathrm{nn}}$ are the nearest-neighbor point of $T_i(p)$ in the current canonical model and its outward-oriented unit normal, respectively; only correspondences within a distance threshold $d_{\max}$ contribute, suppressing erroneous pulls from mismatches. We optimize the per-frame parameters $F_{\theta_i}$ and $[R_i^{g}, t_i^{g}]$ by gradient descent while keeping the canonical model and the parameters of all previous keyframes fixed, stopping early once the residual stops decreasing.

Since this objective depends only on the local geometry of the canonical model, it is simple to optimize and keeps the per-frame cost low, allowing the method to scale to longer video sequences.

Finally, the aligned keyframe point clouds are fused into a unified representation:

\begin{equation}
\hat{\mathcal{P}} = \bigcup_{i \in \mathcal{K}} T_i(\mathcal{P}_i)
\end{equation}

To avoid surface thickening and linear model growth, we fuse aligned point clouds on a uniform voxel grid: points falling into occupied voxels are merged via weighted averaging, while those in newly occupied voxels are directly appended~\cite{niessner2013realtime, sun2026fuseflow}. The model size is capped and periodically voxel-downsampled to ensure bounded nearest-neighbor query cost.

\subsubsection{Gaussian Initialization and Training}

The canonical point cloud $\hat{\mathcal{P}}$ initializing the 3DGS: each point corresponds to a Gaussian $G_k=(\mu_k,\Sigma_k,c_k,\alpha_k)$, where the mean $\mu_k$ is taken from the point coordinate, the covariance $\Sigma_k$ is estimated from the local neighborhood, the color $c_k$ is initialized from the back-projected pixel, and the opacity $\alpha_k$ is initialized to a constant. We then render in the world coordinate frame using the standard 3DGS differentiable rasterization, and supervise photometrically with the RGB images. The loss is a weighted combination of $\mathcal{L}_1$ and D-SSIM:

\begin{equation}
\mathcal{L}_{\mathrm{gaussian}}
= (1-\lambda)\,\mathcal{L}_1(I, \rf)
+ \lambda\,\mathcal{L}_{\mathrm{D\text{-}SSIM}}(I, \rf)
\end{equation}

where $\rf$ is the rendered image, $\mathcal{L}_1 = \|I - \rf\|_1$, $\mathcal{L}_{\mathrm{D\text{-}SSIM}} = 1 - \mathrm{SSIM}(I, \rf)$, and the weight $\lambda = 0.2$.

%% file: sections/6-MoSpace-refine.tex
\begin{figure}[!tbp]
    \centering
    \includegraphics[width=\linewidth]{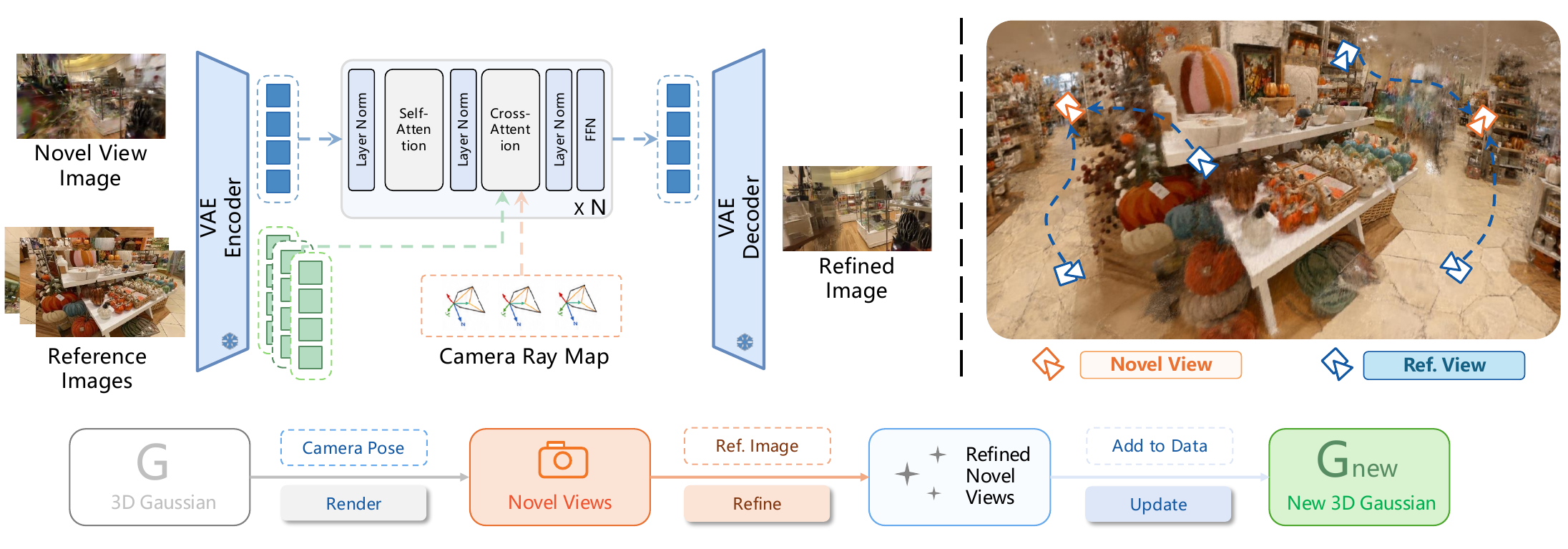}
    \caption{\textbf{The Gaussian Refiner framework.} Diffusion-based view refinement with cross-view attention conditioned on nearby reference images. Iterative render-refine-update loop via interpolated camera trajectories, where refined novel views serve as pseudo-ground-truth for updating the 3DGS representation.}
    \label{fig:refine2_pages}
\end{figure}

\newpage
\subsection{Gaussian Refiner}
\subsubsection{Overview}

Gaussian reconstruction yields a trained 3DGS representation $G=(\mu, \Sigma, \alpha, \mathbf{c})$, where $\mu$, $\Sigma$, $\alpha$, and $\mathbf{c}$ denote the Gaussian centers, covariances, opacities, and colors, respectively. Given a camera pose $C$, a novel view image is rendered from $G$ as $I_C=\mathcal{R}(G,C)$. However, rendering quality typically degrades when $C$ lies far from the training camera poses. To address this, a Gaussian Refiner is introduced to enhance these novel views and leverage the refined results as additional supervision for updating $G$, as shown in Fig.~\ref{fig:refine2_pages}.

\subsubsection{Novel View Refinement}
Specially, diffusion refiner restores the rendered novel image $I_C$, conditioned on nearby reference images $\mathcal{I}_{\mathrm{ref}}(C)$ and their camera poses:
\begin{equation}
I_{\mathrm{refined}}
=
\mathrm{Refiner}_{\theta}
\left(
I_C,\mathcal{I}_{\mathrm{ref}}(C),\alpha_C,C
\right),
\end{equation}
where $\mathrm{Refiner}_{\theta}$ denotes the refinement network. Prior to denoising, noise is blended into $I_C$ via its opacity map $\alpha_C$, concentrating perturbation on unreliable regions. The reference images provide multi-view consistent evidence that suppresses hallucination, while the camera poses encode spatial locations for cross-view reasoning.
The refiner is first trained as a bidirectional video diffusion model and then distilled into a causal autoregressive variant. Initialized from the bidirectional teacher, the causal model is trained with autoregressive rollouts under Distribution Matching Distillation (DMD), enabling efficient generation of long sequences of refined novel views.

\subsubsection{Gaussian Updating}
Leveraging its long-sequence generation capability, the autoregressive refiner restores multiple novel views in a single run, substantially reducing the number of alternations between novel view refinement and Gaussian optimization. The refined views are then added to the training set as pseudo-supervision for optimizing a more accurate 3DGS representation $G_{\mathrm{new}}$.

%% file: sections/7-Efficient.tex
\section{Efficient Inference and Deployment}

MoWorld-1.5 employs diffusion transformers (DiTs) as generators for several tasks, including panorama generation, trajectory planning, and world-observation completion. As generation resolution, temporal horizon, and context length grow, multi-step denoising in DiTs becomes a major computational bottleneck during inference. To reduce inference overhead and support low-latency, high-throughput deployment, we combine cross-device computation partitioning, feature reuse across denoising steps, and sparse computation. Our optimizations span two levels: model-level parallel execution and feature reuse, together with operator-level camera-guided sparse attention.

\subsection{Model-Level Parallelism and Feature Reuse}

At the model level, we combine classifier-free guidance (CFG) parallelism~\cite{ho2022classifierfree}, Ulysses-style context parallelism~\cite{jacobs2023ulysses}, and Cache-DiT-based feature caching~\cite{cachedit2025}. CFG parallelism assigns the forward passes of the two CFG branches to separate device groups, while context parallelism further distributes long-sequence attention within each forward pass. Cache-DiT complements these parallelization strategies by reusing intermediate features across denoising steps to reduce redundant computation.

During CFG inference, the full-conditioning branch consumes all conditioning inputs, whereas the sparse-conditioning branch sets a subset of these inputs to null. The two branches perform independent forward passes on the same noisy latent at the same timestep. We schedule them concurrently on separate device groups and combine their predictions using the guidance scale before the scheduler update. This parallelization reduces the end-to-end latency of each denoising step without modifying the model parameters or the rule used to combine the predictions.

Within each CFG branch, we further employ Ulysses-style context parallelism to partition the attention token sequence across devices. Before attention computation, an all-to-all collective converts sequence partitions into attention-head partitions, such that each device holds the full sequence for a subset of attention heads and performs global attention. A second collective subsequently restores the sequence partitions. Context parallelism distributes global-attention computation and activation storage across devices. It is therefore orthogonal to CFG parallelism: context parallelism distributes computation within each branch, whereas CFG parallelism runs the forward passes of the two branches in parallel on separate device groups.

During multi-step diffusion sampling, Cache-DiT reuses intermediate block residuals when feature changes satisfy the caching policy, thereby skipping the computation of selected blocks. This reuse is approximate, with recomputation governed by feature-change thresholds and cache-scheduling parameters. Text and visual condition encodings that are independent of the timestep are computed only once for each fixed conditioning input. Activation caches are maintained separately for different guidance branches and backbones and are refreshed whenever the sampling request or conditioning input changes.

\subsection{Operator-Level Camera-Guided Sparse Attention}

When completing world observations along a camera trajectory, MoWorld performs attention over a large spatiotemporal token context. As the spatial coverage, frame count, and resolution of the observations increase, the associated attention computation and key/value memory traffic become a major bottleneck for efficient deployment. To address this bottleneck, we design a camera-guided sparse attention operator that dynamically selects the key/value pages participating in attention under a fixed attention budget, thereby reducing the computation and memory accesses associated with unselected context.

Specifically, we combine content relevance derived from current activations with geometric affinity derived from viewing rays to score candidate key/value pages for each query block. Content relevance measures feature-space correspondence, whereas geometric affinity provides a spatial prior based on viewing-direction compatibility and line-of-sight separation, complementing content-based selection. Our method reuses the camera trajectory already used to control view generation and therefore requires no additional camera inputs, guiding attention toward context that is spatially compatible with the current viewpoint.

For each query block $b$, we first reserve mask-eligible initial-frame and local temporal pages, and then select additional pages as follows:
\begin{equation}
\Pi_{b}^{\mathrm{dynamic}}
=
\operatorname{TopK}_{j}
\left(
s_{bj}^{\mathrm{content}}
+
\lambda s_{bj}^{\mathrm{ray}},
\, k_b
\right),
\tag{21}
\end{equation}
where $j$ indexes eligible, unreserved pages, and $k_b$ denotes the remaining budget after counting each reserved page only once, capped by the number of available candidates. The content score $s_{bj}^{\mathrm{content}}$ is normalized by the per-block standard deviation, with a positive floor imposed on the denominator. The bounded ray affinity $s_{bj}^{\mathrm{ray}}$ captures viewing-direction compatibility and line-of-sight separation, while $\lambda$ controls its contribution. Attention is computed only over tokens from the reserved and selected pages, while preserving the original logit computation and masking behavior.

Camera affinities are computed once for each fixed trajectory chunk and reused across attention calls, whereas content scores are derived from the current activations. Because the incomplete renderings and validity masks remain fixed, the associated timestep-independent multi-frame condition encodings can also be reused. These optimizations complement the world generator's existing few-step inference procedure.

We implement selected-page attention in Triton~\cite{tillet2019triton} as an operator-level optimization within MoWorld-1.5. The kernel restricts both attention computation and key/value memory accesses to the reserved and selected pages, thereby coupling camera-guided routing with sparse execution.

%% file: sections/8-Experienments.tex
\section{Experiments}
\input{sections/exer/2-MoPano-360-gen}
\input{sections/exer/2-MoPano-360-recons}
\input{sections/exer/3-MoLM-vlm-expr}

\input{sections/exer/5-MoWorld-exer}
\input{sections/exer/6-MoSpace-experiment}
\input{sections/exer/7-GaussianRefiner-experiment}
\input{sections/exer/8-World-Compare}

%% file: sections/exer/2-MoPano-360-gen.tex
\begin{table*}[!t]
\centering
\caption{Quantitative comparison for I2P panorama generation.}
\label{tab:mopano360-main}
\scriptsize
\setlength{\tabcolsep}{5pt}
\resizebox{\linewidth}{!}{
\begin{tabular}{l|c|cc|cc|ccc}
\toprule
&
\multicolumn{1}{c|}{Fidelity}
&
\multicolumn{2}{c|}{Realism}
&
\multicolumn{2}{c|}{Semantic Alignment}
&
\multicolumn{3}{c}{ERP Boundary Consistency}
\\
Method
&
PSNR$\uparrow$
&
FID$\downarrow$
&
OmniFID$\downarrow$
&
CLIP-I$\uparrow$
&
CLIP-T$\uparrow$
&
DS$\downarrow$
&
LRCE$\downarrow$
&
wrap-disc$\downarrow$
\\
\midrule

Diffusion360
&14.33
&157.55
&190.14
&0.598
&0.270
&1.217
&0.474
&0.023
\\

HY-Pano-2.0
&12.10
&130.76
&151.69
&0.615
&\textbf{0.277}
&1.502
&0.431
&0.027
\\

GenEx
&16.50
&134.31
&155.94
&\textbf{0.721}
&0.270
&3.532
&0.413
&0.048
\\

HY-World-1.0
&13.71
&136.21
&154.57
&0.645
&\textbf{0.277}
&1.072
&0.448
&0.021
\\

OpenCubeDiff
&13.97
&169.15
&188.28
&0.640
&0.248
&--
&0.565
&--
\\

MoPano-360 (Ours)
&\textbf{31.83}
&\textbf{82.38}
&\textbf{111.20}
&0.668
&0.268
&\textbf{0.768}
&\textbf{0.259}
&\textbf{0.011}
\\

\bottomrule
\end{tabular}}
\end{table*}

\begin{figure*}[!t]
    \centering
    \includegraphics[width=\linewidth]{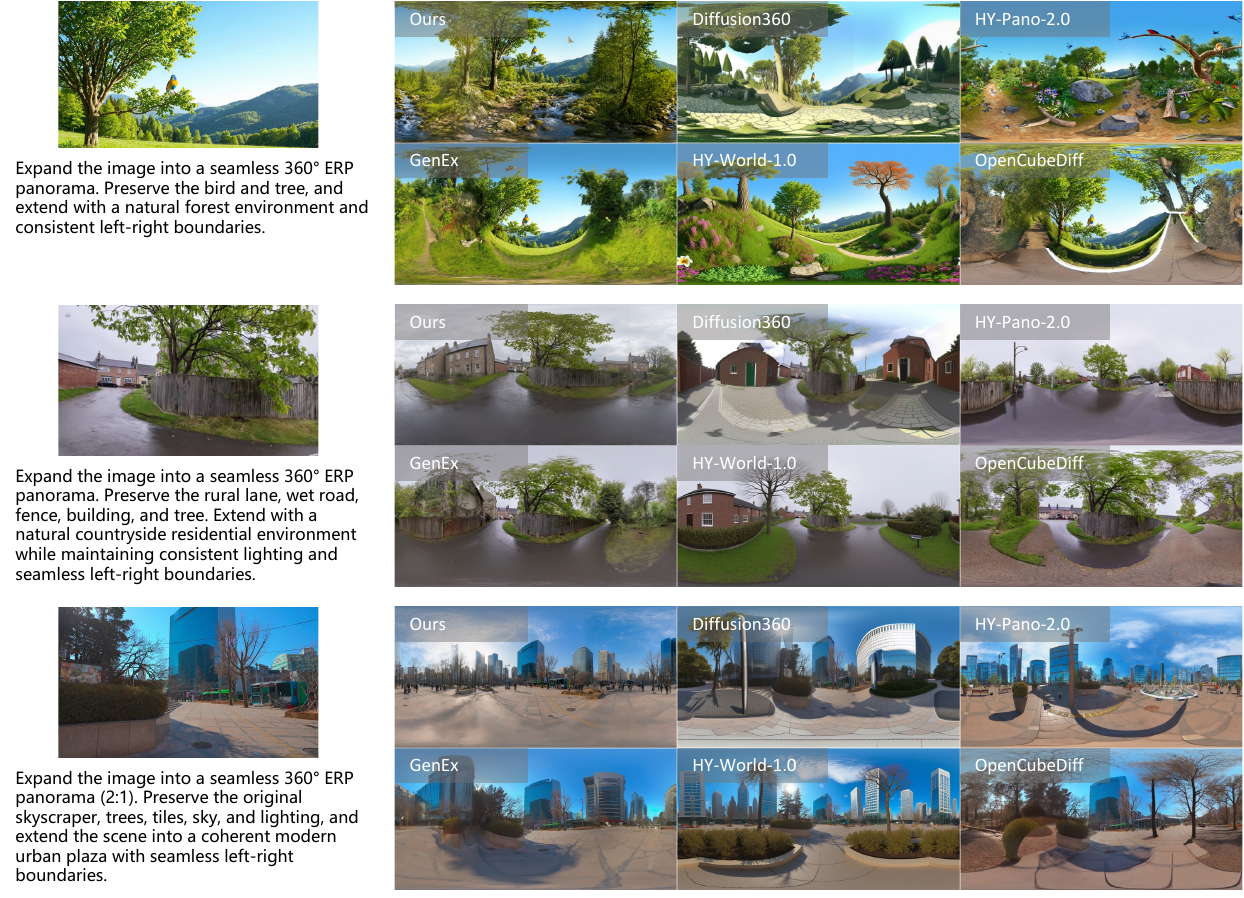}
    \caption{Qualitative comparison of MoPano-360 with previous I2P panorama generation methods. 
    MoPano-360 preserves the input perspective content while generating coherent unseen regions with improved ERP boundary continuity.}
    \label{fig:mopano360_comparison}
\end{figure*}

\subsection{Results and Analysis of World Prior Initialization}
\label{sec:mopano360-results}
In this section, we evaluate MoPano-360 on the image-to-panorama (I2P) generation and reconstruction task. All methods take the same perspective image and text prompt as input and generate a $1024{\times}2048$ equirectangular (ERP) panorama.

\subsubsection{MoPano-360 Generation}
\paragraph{Quantitative results.} First, we compare MoPano-360 with representative panorama generation methods, including Diffusion360, HY-Pano-2.0, GenEx, HY-World-1.0, and OpenCubeDiff.
Tab.~\ref{tab:mopano360-main} summarizes the quantitative comparison.
We evaluate panorama generation from four aspects: input fidelity, visual
realism, semantic alignment, and ERP boundary consistency.
Input fidelity is measured by input-region PSNR, FID and OmniFID evaluate the
realism and distribution similarity of generated panoramas, CLIP-I and CLIP-T
measure consistency with the input image and text prompt, and DS, LRCE, and
wrap-disc assess the horizontal continuity of the ERP wrap-around boundary.
Note that the ERP boundary metrics of OpenCubeDiff are not reported, since its
cube-to-ERP conversion introduces a column-copy operation at the wrap boundary,
making direct seam comparison unreliable.

As shown in Tab.~\ref{tab:mopano360-main}, MoPano-360 achieves improved performance in
input preservation, visual realism, and panorama consistency.
The input-region PSNR reaches 31.83\,dB, indicating that the proposed
two-stage generation strategy better preserves the appearance and local
structures of the observed perspective region.
Meanwhile, MoPano-360 obtains lower FID and OmniFID scores compared with
previous approaches, suggesting more realistic global scene distributions.
The CLIP-based metrics remain comparable with existing methods, while the
improved fidelity demonstrates a better balance between semantic consistency
and visual preservation.
Furthermore, MoPano-360 achieves lower DS, LRCE, and wrap-disc values,
indicating that the proposed roll-and-regenerate strategy effectively reduces
discontinuities at the longitude wrap boundary and improves ERP panorama
continuity.

\begin{figure*}[!t]
    \centering
    \includegraphics[width=\linewidth]{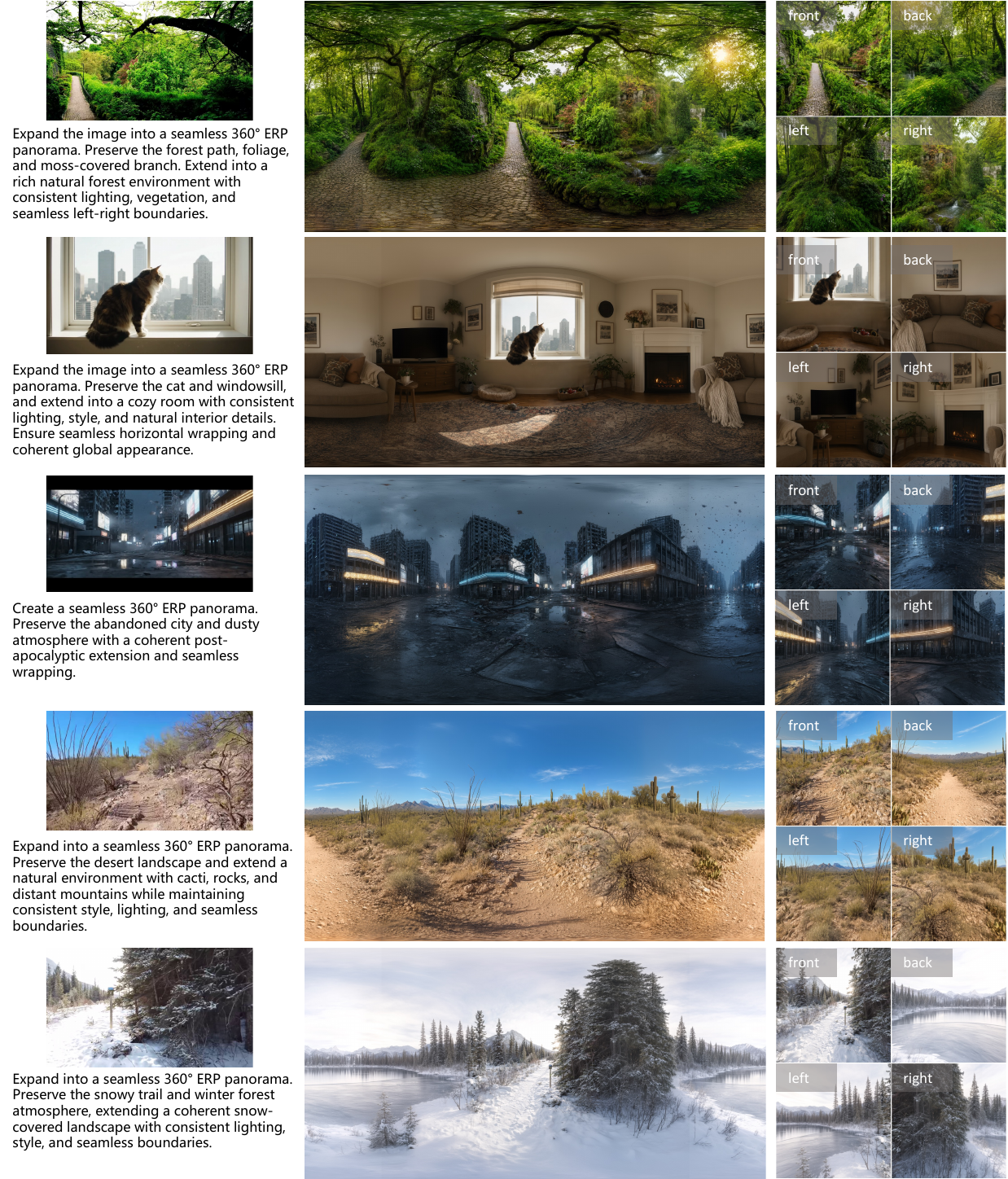}
    \caption{Multi-view visualization of the panorama generated by MoPano-360.
    The generated ERP panorama is rendered into four perspective views from the
    front, back, left, and right directions, demonstrating the consistency and
    coherence of the synthesized $360^\circ$ environment.}
    \label{fig:mopano360_multiview}
\end{figure*}

\paragraph{Qualitative results.}
Fig.~\ref{fig:mopano360_comparison} and
\ref{fig:mopano360_multiview} present qualitative comparisons and
multi-view visualization of MoPano-360.
Fig.~\ref{fig:mopano360_comparison} compares MoPano-360 with previous I2P
panorama generation methods.
Compared with existing approaches, MoPano-360 better preserves the appearance
and structure of the input perspective region, including object identity,
textures, and local details, while previous methods may introduce content drift
or structural inconsistencies during panorama expansion.
For the unseen regions, MoPano-360 generates more coherent global layouts and
consistent visual styles with fewer ERP wrap-around artifacts, such as
duplicated structures, illumination differences, and transition
discontinuities.

Fig.~\ref{fig:mopano360_multiview} further visualizes the generated ERP
panorama together with perspective views rendered from different viewpoints.
The rendered views maintain consistent scene appearance and spatial structures
across viewing directions, demonstrating that MoPano-360 generates a coherent
$360^\circ$ environment rather than independent locally synthesized regions.
These qualitative observations are consistent with the quantitative evaluation
and highlight the effectiveness of MoPano-360 in preserving input content,
completing unseen environments, and generating seamless ERP panoramas.

%% file: sections/exer/2-MoPano-360-recons.tex
\subsubsection{MoPano-360 Reconstruction}
\label{sec:pano-reconstruct}

The geometric effectiveness of the proposed perspective-view depth fusion pipeline is evaluated through panoramic depth estimation. For each depth estimator, full-panorama prediction is compared against the perspective-view fusion strategy while holding the estimator fixed, thereby assessing whether the proposed fusion process yields more accurate and stable geometric results. Improved panoramic depth directly translates to higher-quality back-projected 3D point clouds, thereby supporting more reliable geometric initialization for subsequent reconstruction.

The evaluation is conducted with three representative depth estimators---DA3 (Depth Anything 3)~\cite{DA3}, DAP (Depth Any Panoramas)~\cite{DAP}, and VGGT-Omega~\cite{vggt-omega}---on two panoramic depth benchmarks, Stanford2D3D and Matterport3D. For each estimator, two panoramic depth generation strategies are compared. The first strategy directly applies the estimator to the complete equirectangular panorama (ERP) to predict a full panoramic depth map. The second strategy incorporates the same estimator within the proposed perspective-view fusion pipeline: the ERP panorama is sampled into multiple perspective views, depth is estimated in each local view, and the local predictions are subsequently reprojected and fused back into the ERP domain. In each paired comparison, the depth estimator, input panorama, valid mask, and evaluation metrics are held unchanged, enabling the performance difference to be directly attributed to the perspective-view decomposition, reprojection, and fusion process.

As different depth estimators may produce varying global metric scales, fixed-scale calibration is adopted and the final metrics are reported on held-out test samples. All methods employ the same calibration, test split, valid mask, and evaluation metrics. The perspective-view sampling parameters are determined on validation samples and subsequently held fixed, ensuring a consistent evaluation protocol across all paired comparisons.

\paragraph{Quantitative results.}
Tab.~\ref{tab:pano-depth-main} summarizes the quantitative comparison in terms of AbsRel, RMSE, and $\delta_1$. AbsRel corresponds to the mean relative depth error over valid pixels, RMSE reflects the absolute metric deviation of the predicted depth, and $\delta_1$ indicates the percentage of valid pixels whose predictions fall within the standard accuracy threshold of the ground truth. Lower values are preferable for AbsRel and RMSE, whereas higher values are desired for $\delta_1$.
\begin{table*}[t]
\centering
\caption{Quantitative comparison of panoramic metric depth estimation. Each depth estimator is evaluated both as a full-panorama predictor and as the per-view depth predictor inside our perspective-fusion pipeline. Bold numbers indicate the better result between the two generation strategies under the same depth estimator and dataset, rather than the global best across different estimators.}
\label{tab:pano-depth-main}
\scriptsize
\setlength{\tabcolsep}{5pt}

\resizebox{0.85\linewidth}{!}{
\begin{tabular}{l|ccc|ccc}
\toprule
&
\multicolumn{3}{c|}{Stanford2D3D}
&
\multicolumn{3}{c}{Matterport3D}
\\
Method
&
AbsRel$\downarrow$
&
RMSE$\downarrow$
&
$\delta_1\uparrow$
&
AbsRel$\downarrow$
&
RMSE$\downarrow$
&
$\delta_1\uparrow$
\\
\midrule

Depth Anything 3
&0.2537&0.7103&0.6286&0.4456&0.8291&0.4503
\\
Ours w/ Depth Anything 3
&\textbf{0.2136}&\textbf{0.6794}&\textbf{0.6397}&\textbf{0.3680}&\textbf{0.7376}&\textbf{0.5259}
\\
\midrule
DAP
&0.3402&1.0284&0.3636&0.1960&0.7482&0.7739
\\
Ours w/ DAP
&\textbf{0.2739}&\textbf{0.9469}&\textbf{0.5627}&\textbf{0.1939}&\textbf{0.7468}&\textbf{0.7778}
\\
\midrule
VGGT-Omega
&0.2931&0.9649&0.5379&0.4222&0.9197&0.4197
\\
Ours w/ VGGT-Omega
&\textbf{0.2660}&\textbf{0.7909}&\textbf{0.5693}&\textbf{0.3798}&\textbf{0.7922}&\textbf{0.4334}
\\

\bottomrule
\end{tabular}}
\end{table*}

The results are interpreted through paired comparisons under the same depth estimator. 

DA3 achieves consistent improvements on both datasets, demonstrating that perspective-view fusion enhances full-panorama depth prediction without modifying the underlying model. The gains are more pronounced on Matterport3D, with AbsRel reduced by 0.0776, RMSE by 0.0915, and $\delta_1$ increased by 0.0756. On Stanford2D3D, improvements are observed across all three metrics with a smaller yet consistent margin.

DAP exhibits dataset-dependent behavior. On Stanford2D3D, where the full-panorama baseline is relatively weaker, the proposed fusion process improves all three metrics, most notably yielding a $\delta_1$ gain of 0.1991. On Matterport3D, the full-panorama DAP prediction is already strong; nevertheless, the fused result still provides consistent improvements, with AbsRel reduced from 0.1960 to 0.1939, RMSE from 0.7482 to 0.7468, and $\delta_1$ increased from 0.7739 to 0.7778. These marginal yet directionally consistent changes suggest that when the full-panorama prediction is already stable, the fusion process preserves that stability while introducing limited but reliable gains.

VGGT-Omega also benefits from the proposed fusion strategy on both datasets. Notably, its RMSE reduction is the largest among all comparisons, reaching 0.1740 on Stanford2D3D and 0.1275 on Matterport3D.

Across these paired comparisons with the depth estimator held fixed, the observed gains can be attributed primarily to the improved panoramic depth generation strategy. Direct prediction on ERP panoramas is affected by projection distortion, disturbing local structural boundaries, occlusion relationships, and spatial scale. By decomposing the panorama into local perspective views, each region is represented in a form closer to standard camera images, thereby better matching the input distribution of many depth estimators. After reprojection and fusion, these local estimates are reorganized into a complete panoramic depth map with a more consistent spatial layout and structural structural boundaries. As the panoramic depth map is subsequently back-projected into a 3D point cloud, the stable improvements in depth metrics are expected to support more reliable point-cloud initialization for panorama reconstruction.

\begin{figure*}[t]
    \centering
    \centering
    \includegraphics[width=\linewidth]{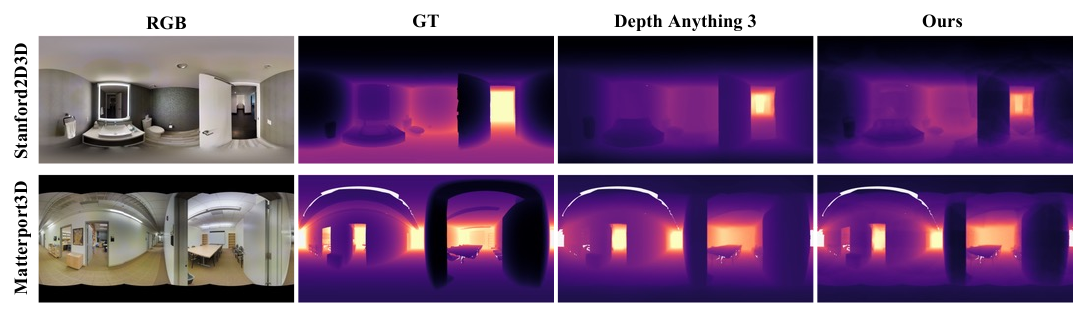}
    \caption{Qualitative comparison of full-panorama depth estimation. Compared to Depth Anything 3, our method produces more accurate depth predictions on representative samples from both Stanford2D3D and Matterport3D.}
    \label{fig:pano-depth-comparison}
\end{figure*}

\paragraph{Qualitative results.}
Fig.~\ref{fig:pano-depth-comparison} presents a qualitative comparison of full-panorama depth estimation. In comparison with Depth Anything 3, our approach yields notably more accurate depth predictions across representative scenes from Matterport3D and Stanford2D3D.

%% file: sections/exer/3-MoLM-vlm-expr.tex
\subsection{Results and Analysis of World Interpretation}
\label{sec:scene-disjoint-grounding}

The proposed geometry-aware, language-conditioned localization model is
denoted \textit{MoLM}. It combines dual-pathway visual representation
learning with explicit geometric supervision and language-conditioned
endpoint regression. Evaluation is conducted on a scene-disjoint
generalization split containing 1,000 examples from eight held-out scenes
excluded from both training and development. Each example consists of an RGB
observation and a referring instruction, with the model predicting the target
center in the normalized $0$--$1000$ image coordinate system. All methods use
the same images, prompts, coordinate convention, and evaluation set. To avoid
penalizing harmless variations in response style, predictions are scored by
extracting the first valid numerical $(x,y)$ pair, while any preceding
explanation is ignored.

\paragraph{Metrics.}
We measure the Euclidean distance between the predicted and ground-truth
coordinates for each sample. We report the percentage of predictions within
100 coordinate units ($\mathrm{Acc}_{100}$), together with the mean, median,
and 90th-percentile ($P_{90}$) localization errors. Higher
$\mathrm{Acc}_{100}$ and lower distance errors indicate better performance.
All distances are computed in the normalized $0$--$1000$ coordinate space and
reported in pixel units for consistency with the benchmark convention.

\paragraph{Quantitative results.}
Tab.~\ref{tab:scene-disjoint-grounding} summarizes the results.
MoLM achieves the strongest performance among the retained baselines on
all four criteria. It reaches an $\mathrm{Acc}_{100}$ of $32\%$, which is
3.0 percentage points higher than the strongest competing baseline. MoLM
also obtains the lowest mean error of 172.8 and median error of 160.9.
The reduction of the $P_{90}$ error to 311.5 is particularly important,
as it indicates fewer catastrophic localization failures under scene
shift. The reported MoLM result corresponds to the checkpoint obtained
after 3,000 optimization steps.

\begin{table*}[!t]
\centering
\caption{Scene-disjoint endpoint-grounding generalization on 1,000
held-out examples from eight unseen scenes. Higher
$\mathrm{Acc}_{100}$ and lower distance errors are better.}
\label{tab:scene-disjoint-grounding}
\scriptsize
\setlength{\tabcolsep}{5pt}
\resizebox{0.85\linewidth}{!}{
\begin{tabular}{lcccc}
\toprule
Model
&
$\mathrm{Acc}_{100}\uparrow$
&
Mean $d_2\downarrow$
&
Median $d_2\downarrow$
&
$P_{90}(d_2)\downarrow$
\\
\midrule

Qwen/Qwen3.5-397B-A17B
&29\%
&199.1
&163.6
&393.0
\\

Qwen/Qwen3-VL-32B-Thinking
&23\%
&226.1
&187.2
&405.1
\\

Pro/moonshotai/Kimi-K2.6
&19\%
&219.7
&193.1
&388.3
\\

Qwen3.8-Max
&26\%
&233.3
&171.4
&328.2
\\

GPT-4o
&26\%
&183.6
&183.1
&349.1
\\

M o LM (Ours)
&\textbf{32\%}
&\textbf{172.8}
&\textbf{160.9}
&\textbf{311.5}
\\

\bottomrule
\end{tabular}}
\end{table*}

%% file: sections/exer/5-MoWorld-exer.tex
\subsection{Results and Analysis of World Generation}

At test time, the upstream modules provide a scene point cloud $\mathcal{P}$ and a target camera trajectory $\tau$ in the same coordinate system. We first render the point cloud along this trajectory to obtain an incomplete video $\tilde{\mathbf{x}}_{1:T}$ and validity masks $\mathbf{m}_{1:T}$. The adapted model then takes them together with the text condition and target trajectory to generate a complete video in a single pass.

\begin{figure*}[t]
    \centering
    \includegraphics[width=\textwidth]{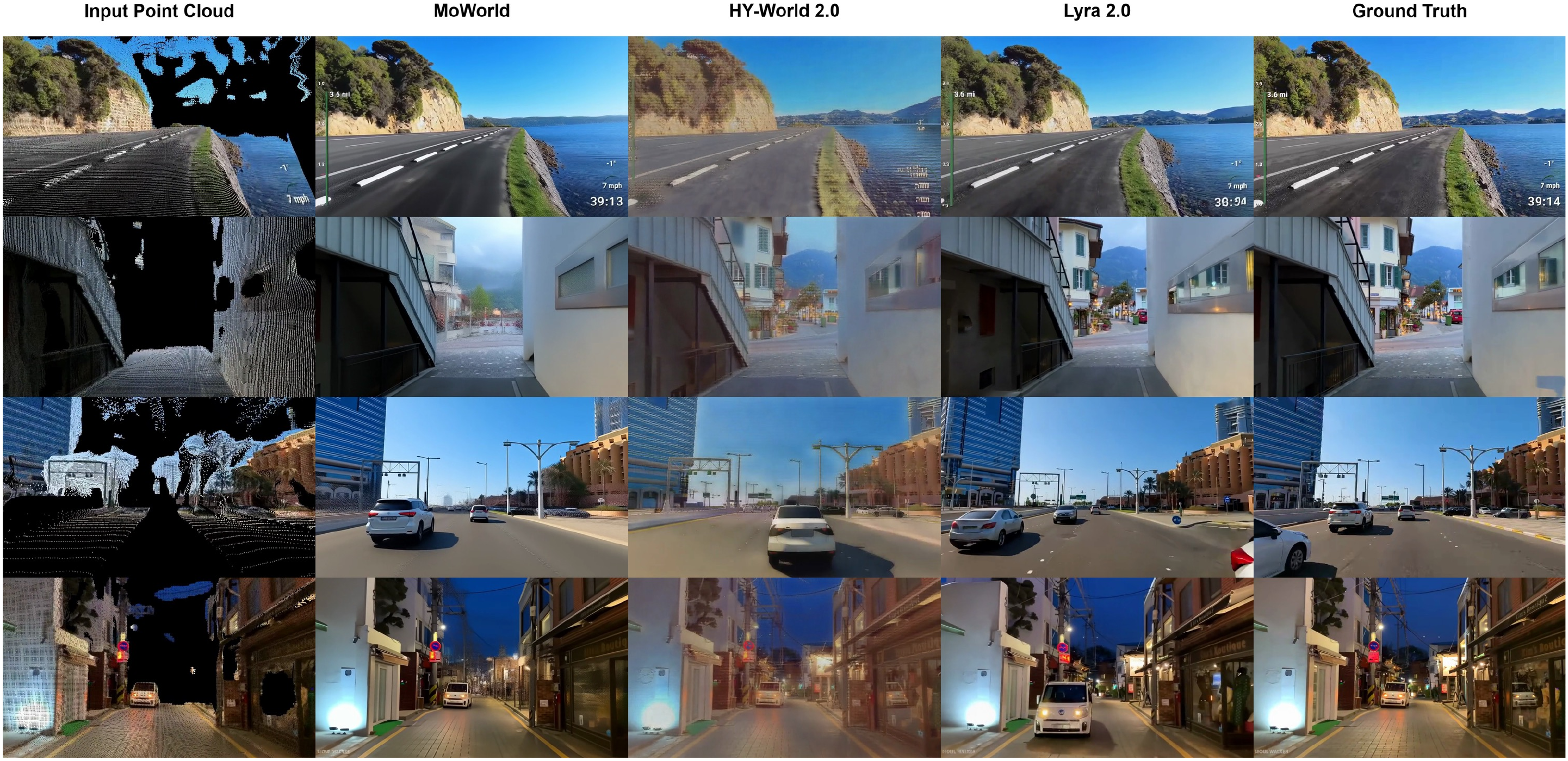}
    \caption{\textbf{Qualitative comparison on real-world sequences.} From left to right: the input point-cloud rendering, our model fine-tuned from MoWorld, HY-World~2.0~\cite{hyworld2.0}, Lyra~2.0~\cite{lyra2.0}, and the ground-truth target frame. Each row shows frame 80 from a different scene. Our model completes large unobserved regions while better preserving scene layout and structural boundaries, whereas the competing methods exhibit more visible blur or content drift.}
    \label{fig:moworld_realworld_qualitative}
\end{figure*}

Fig.~\ref{fig:moworld_realworld_qualitative} compares our model with HY-World~2.0~\cite{hyworld2.0} and Lyra~2.0~\cite{lyra2.0} on selected real-world sequences. For brevity, we denote our MoWorld-based fine-tuned model as MoWorld in the figure. The input point-cloud renderings contain large holes caused by occlusions and incomplete observations. Across coastal roads, urban alleys, and driving scenes, our model completes unobserved regions with high fidelity while better preserving architectural structures and object layouts. In contrast, competing methods are more prone to blurring, ghosting, and drift in scene content and geometry.

%% file: sections/exer/6-MoSpace-experiment.tex
\begin{figure}[!t]
    \centering
    \includegraphics[width=\linewidth]{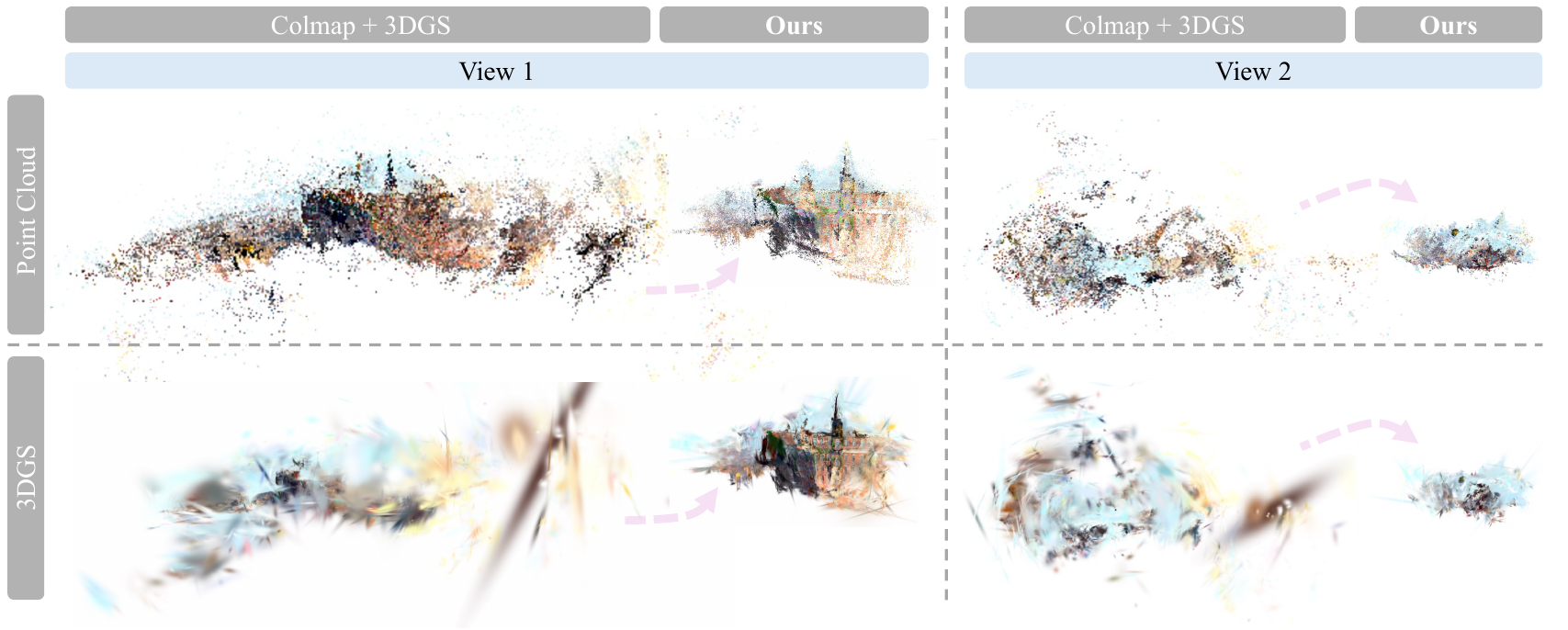}
    \caption{\textbf{Comparison of point cloud initialization and reconstructed Gaussian representations.} Two viewpoints are shown, with the corresponding point clouds (top) and 3DGS reconstructions (bottom). The left and right columns show COLMAP+3DGS and our method, respectively. Our method produces a more compact initialization and more concentrated Gaussian distributions.}
    \label{fig:compactness}
\end{figure}

\begin{figure}[!t]
    \centering
    \includegraphics[width=\linewidth]{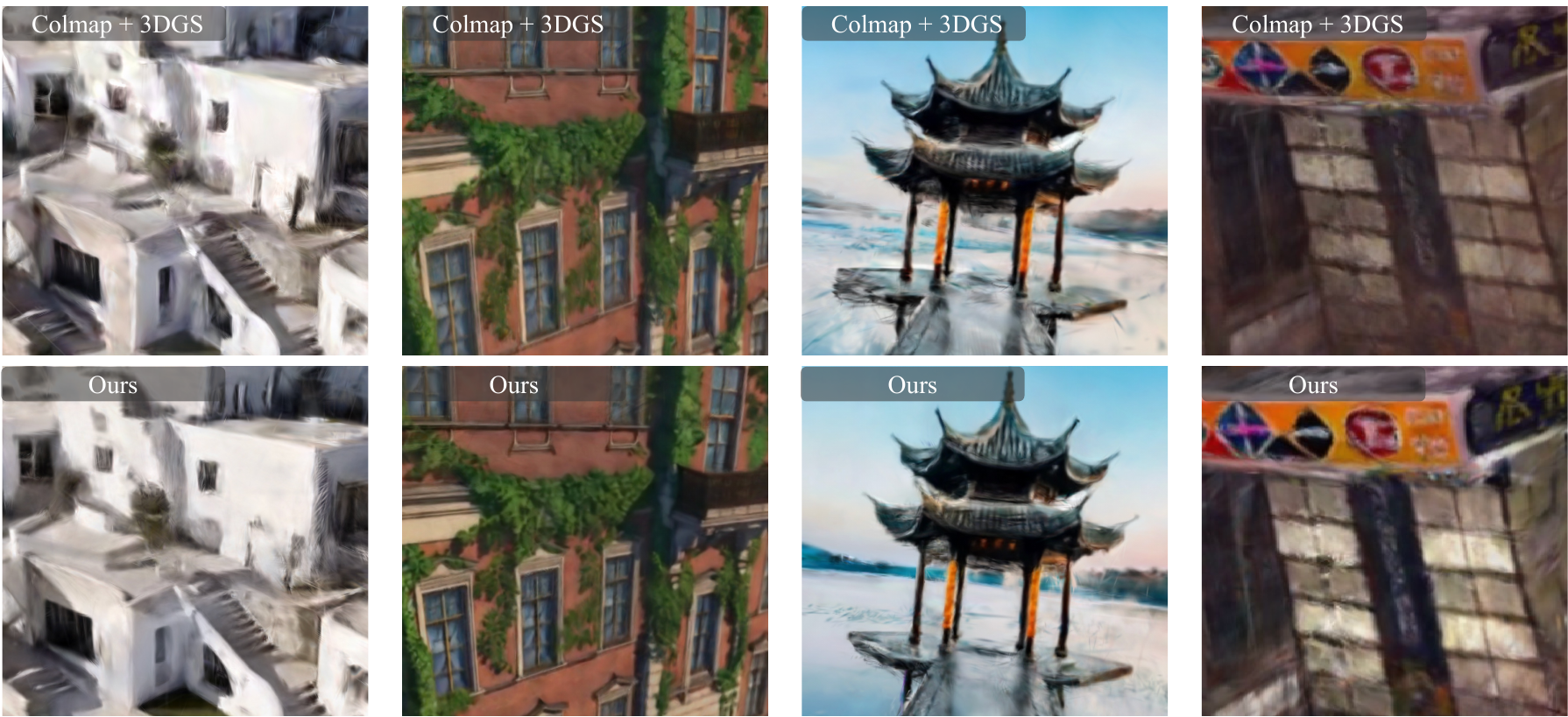}
    \caption{\textbf{Qualitative comparison of reconstructed 3D Gaussian representations.} Each column corresponds to one scene, with COLMAP+3DGS shown on the top and our method shown on the bottom. Our method achieves sharper and more coherent Gaussian reconstructions with aligned canonical point cloud initialization.}
    \label{fig:multi_scene}
\end{figure}

\subsection{Results and Analysis of World Reconstruction}


We evaluate on a set of video clips produced by a video generation model, spanning diverse scene types and camera motions. We compare against the standard reconstruction pipeline, in which COLMAP is run on the same frames to obtain an SfM reconstruction, and the resulting sparse point cloud is used to initialize 3DGS training. Both pipelines share the same 3DGS implementation, the same number of training iterations, and the same input images; the only difference lies in the initialization geometry, the sparse SfM reconstruction for the baseline versus the canonical point cloud obtained from keyframe non-rigid alignment for our method. Any performance gap can therefore be attributed to the initialization geometry rather than to the renderer or training configuration.

\paragraph{Compactness of the Gaussian Distribution}

The difference between the two methods is already visible at the initialization stage, before any 3DGS training takes place. Because a generated video is not rendered from a strictly consistent 3D scene, observations of the same surface can become geometrically inconsistent across frames; the SfM reconstruction, which relies on rigid-scene assumptions and feature consistency, cannot reliably reconcile these deviations and instead accumulates them as scattered, noisy points that spread away from the true surface. In contrast, the canonical point cloud produced by our keyframe non-rigid alignment explicitly reconciles these cross-frame offsets, resulting in a point cloud that is compact and closely follows the true surface geometry.

This difference in initialization propagates directly into the trained 3DGS reconstruction. When the initial point cloud contains cross-frame conflicts, the optimization process tends to compensate for these inconsistent observations by creating additional Gaussians and shifting some Gaussians away from the true surface and displacing some of them away from the true surface. This produces a surface that is ``inflated'' into a thick layer, accompanied by a substantial number of floating Gaussians corresponding to no real structure. Such floaters are easily overlooked along the original camera trajectory, where they are often occluded by foreground content or happen to coincidentally fit the observations, but become clearly visible once the scene is viewed from outside that trajectory.

Fig.~\ref{fig:compactness} compares both the initialization point clouds and the resulting 3DGS reconstructions from the two methods, across two viewpoints.

\paragraph{Comparison across Scenes}

To further illustrate the generality of our approach, Fig.~\ref{fig:multi_scene} presents comparisons across several scenes with presents qualitative comparisons across multiple scenes. In regions of complex geometry where cross-frame inconsistency is more pronounced, the baseline reconstruction consistently exhibits ghosting and loose surfaces, while our method preserves intact structure and sharp boundaries.

%% file: sections/exer/7-GaussianRefiner-experiment.tex
\begin{table}[!t]
\centering
\caption{Quantitative comparison of Gaussian refinement methods. Results are averaged over four scenes.}
\label{tab:gaussian-refiner-results}
\begin{tabular}{lccc}
\toprule
Method & PSNR $\uparrow$ & SSIM $\uparrow$ & LPIPS $\downarrow$ \\
\midrule
Initial 3DGS & 25.1070 & 0.8188 & 0.2629 \\
Difix3D      & 24.5866 & 0.8182 & 0.2592 \\
FreeFix      & 22.6703 & 0.7687 & 0.3328 \\
Ours         & \textbf{25.1470} & \textbf{0.8237} & \textbf{0.2432} \\
\bottomrule
\end{tabular}
\end{table}

\begin{figure}[!t]
    \centering
    \makebox[\linewidth][c]{%
        \includegraphics[
            width=1.06\linewidth,
            trim=2bp 2bp 2bp 2bp,
            clip
        ]{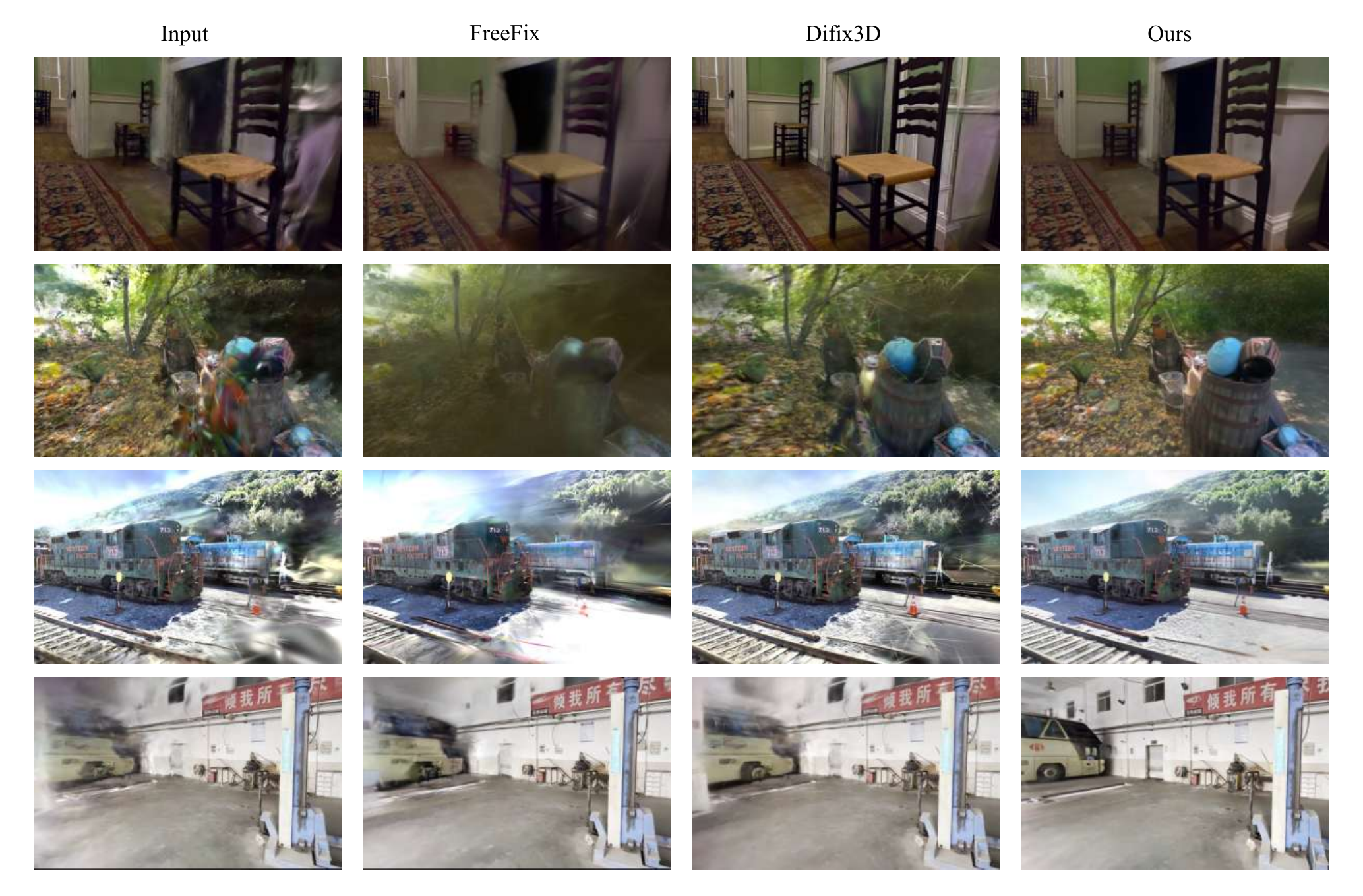}%
    }
    \caption{\textbf{Qualitative comparison of Gaussian refinement methods.}
    We compare the initial 3DGS renderings with our method, Difix3D~\cite{wu2025difix3d+}, and
    FreeFix~\cite{zhou2026freefix} across four reconstructed scenes.}
    \label{fig:gaussian-refiner-qualitative}
\end{figure}

\subsection{Results and Analysis of Gaussian Refinement}
\label{sec:gaussian-refiner-results}

We evaluate the Gaussian Refiner on novel-view rendering and free-viewpoint
navigation across four reconstructed scenes. We compare our method with
FreeFix~\cite{zhou2026freefix} and Difix3D~\cite{wu2025difix3d+} under the same 3DGS reconstruction and evaluation
protocol. For each scene, every eighth view is held out as a test view,
following the standard 3DGS evaluation setting, while the remaining views are
used for reconstruction. Starting from the initial 3DGS representation, each
method refines rendered novel views and uses the refined results as
pseudo-supervision to retrain the Gaussian representation. All methods use the
same training and test views and are evaluated on the same held-out images.

\paragraph{Metrics.}
We evaluate the final retrained 3DGS representations using PSNR, SSIM, and
LPIPS on the held-out test views. PSNR and SSIM measure pixel-level fidelity
and structural similarity, while LPIPS measures perceptual similarity in deep
feature space. Higher PSNR and SSIM and lower LPIPS indicate better
reconstruction quality. Results are averaged over all four scenes.

\paragraph{Results.}
As shown in Tab.~\ref{tab:gaussian-refiner-results}, our method achieves
25.1470 PSNR, 0.8237 SSIM, and 0.2432 LPIPS, outperforming Difix3D and FreeFix
on all three metrics. Compared with the initial 3DGS, our method maintains
nearly unchanged PSNR while improving both SSIM and LPIPS. As illustrated in
Fig.~\ref{fig:gaussian-refiner-qualitative}, our method also suppresses
rendering artifacts while better preserving scene structure and appearance,
whereas the competing methods introduce more visible distortion or blur.
These results demonstrate that our Gaussian Refiner provides more reliable
pseudo-supervision for improving the underlying 3DGS representation.

%% file: sections/exer/8-World-Compare.tex
\begin{table}[t]
  \centering
  \caption{Quantitative comparison with Marble~\cite{worldlabs_marble_2025}.
  Rendered views of the 3D Gaussian world are evaluated using six no-reference
  image quality metrics: NIQE, Laplacian variance, entropy, RMS contrast,
  MUSIQ~\cite{ke2021musiq}, and CLIP-IQA~\cite{wang2023clipiqa}, along with
  the DOVER~\cite{wu2023dover} overall video quality score.
  The best result for each metric is highlighted.}
  \label{tab:multiview_quality}
  \resizebox{\columnwidth}{!}{%
  \begin{tabular}{lccccccc}
    \toprule
    Method & NIQE $\downarrow$ & Lap.\ Var.\ $\uparrow$ & Entropy $\uparrow$
           & RMS Contrast $\uparrow$ & MUSIQ $\uparrow$ & CLIP-IQA $\uparrow$
           & DOVER $\uparrow$ \\
    \midrule
    Marble & 7.065 & 15.644 & 6.876 & 45.832 & 29.715 & 0.2052 & 0.5908 \\
    Ours   & \textbf{5.820} & \textbf{38.353} & \textbf{6.987} & \textbf{48.310}
           & \textbf{36.933} & \textbf{0.2252} & \textbf{0.5954} \\
    \bottomrule
  \end{tabular}%
  }
\end{table}

\begin{figure*}[!t]
\centering
\includegraphics[width=\textwidth]{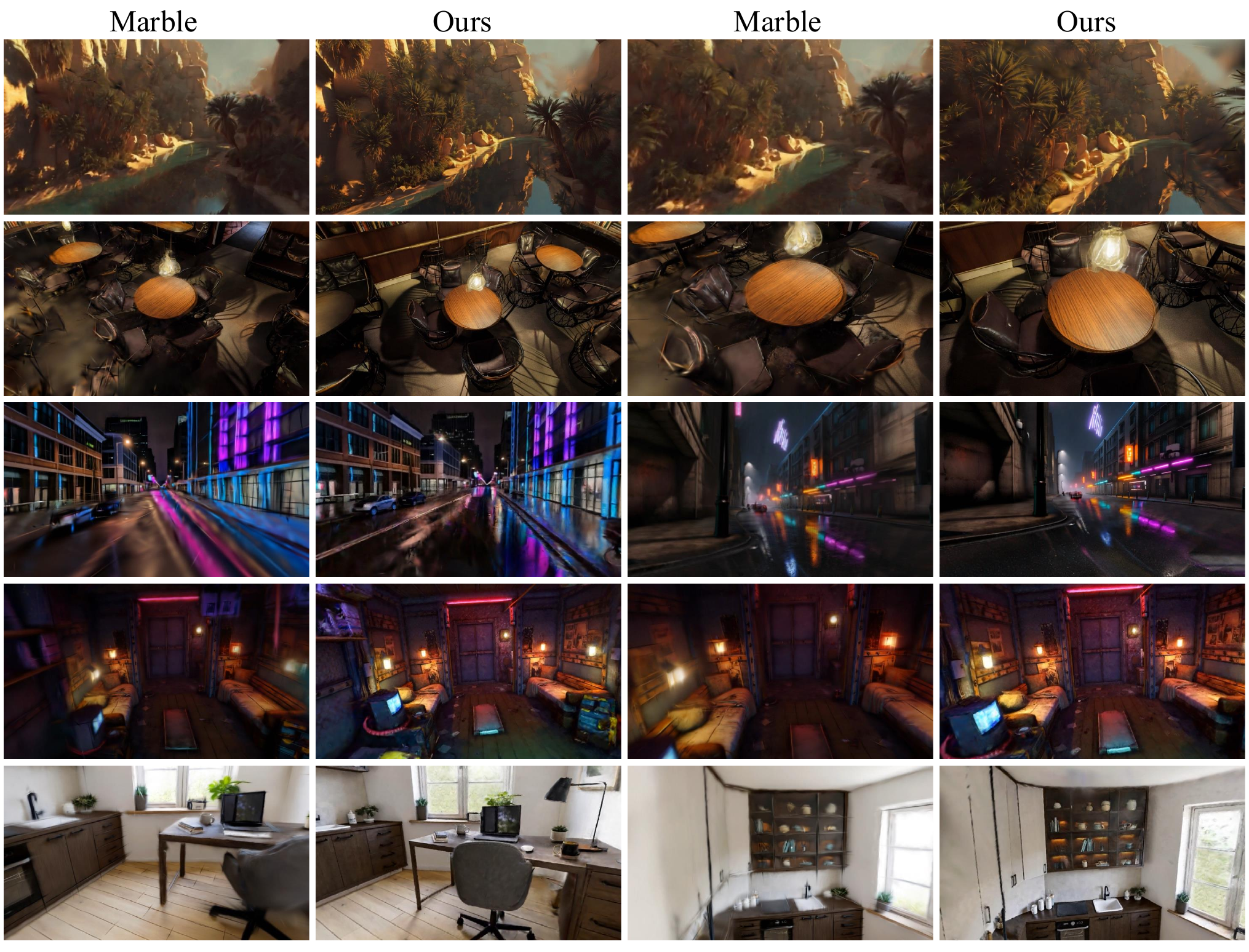}
\caption{Qualitative comparison with Marble~\cite{worldlabs_marble_2025}. Results are presented for multiple scenes, each rendered from several camera viewpoints. Our method consistently outperforms Marble in every scene and from every angle, yielding cleaner object surfaces, finer geometric details, and sharper edges, whereas Marble exhibits blurred textures and distorted boundaries.}
\label{fig:moworld_compare_marble}
\end{figure*}

\subsection{Results and Analysis of Single-Stage World Generation}

\paragraph{Experimental setup.}
We evaluate the single-stage feed-forward variant of MoWorld-1.5, trained
using outputs from the multi-stage model as intermediate supervision.
We feed the same input images to this model and to
Marble~\cite{worldlabs_marble_2025}, and let each system reconstruct a
complete 3D world from them. Since no ground-truth geometry or appearance
is available for these real-world scenes, we assess reconstruction quality
by rendering the resulting 3D Gaussian worlds from a set of novel camera
viewpoints and evaluating the rendered images. Qualitative results are
shown in Fig.~\ref{fig:moworld_compare_marble}, and quantitative results
measured with six widely used no-reference image quality metrics are
reported in Tab.~\ref{tab:multiview_quality}.

\paragraph{Qualitative comparison.}
As shown in Fig.~\ref{fig:moworld_compare_marble}, our method consistently
produces higher-quality worlds than Marble across all scenes and all camera
viewpoints. The worlds generated by our method exhibit cleaner object surfaces,
finer geometric details, and sharper structural edges. In contrast, Marble
frequently yields blurred textures and distorted object boundaries, and these
artifacts become more pronounced at viewpoints that deviate substantially from
the input views, indicating that its reconstruction degrades with view
disparity. Our method remains stable under such viewpoint changes, faithfully
preserving fine-grained appearance and geometry, which suggests that it learns a more accurate and view-consistent representation of the scene.

\paragraph{Quantitative comparison.}
As reported in Tab.~\ref{tab:multiview_quality}, our method outperforms Marble
on all seven metrics. The lower NIQE indicates renderings closer to
natural-image statistics, while the substantially higher Laplacian variance
reflects sharper edges and richer high-frequency details, echoing the blurred
textures in Marble's results. Higher entropy and RMS contrast further indicate
more informative and contrast-rich views. In addition, our method achieves
higher MUSIQ and CLIP-IQA scores, confirming better perceptual quality as
assessed by deep learning-based evaluators, and a higher DOVER score suggests
superior overall quality of the rendered view sequences. 
Inspired by \cite{gong2025visionary}, we develop an in-house renderer for efficient 3D Gaussian rendering.
Overall, both
qualitative and quantitative results confirm that our method reconstructs
worlds of higher quality than Marble.

%% file: sections/9-Discussion.tex

%% file: sections/10-Conclusion.tex
\section{Conclusion}
MoWorld-1.5 extends MoWorld~\cite{moxin2026moworld} from video synthesis to reconstruction-native world modeling, unifying generative priors with explicit 3D reconstruction to produce persistent, efficiently renderable Gaussian worlds. By coordinating panoramic world-prior initialization, semantic interpretation, trajectory planning, spatially consistent observation generation, and Gaussian reconstruction and refinement, MoWorld-1.5 converts limited observations into coherent 3D environments that support free-viewpoint navigation. The multi-stage formulation provides explicit geometric grounding throughout world construction, while the single-stage feed-forward variant internalizes this workflow through intermediate supervision, enabling faster inference and lower deployment costs. Extensive experiments demonstrate its strong performance in novel-view generation, cross-view consistency, reconstruction stability, and Gaussian rendering quality. These results highlight the value of treating generative models not merely as video synthesizers, but as observation-expansion mechanisms coupled with explicit spatial representations, offering a promising path toward interactive and simulation-ready world models.

%% file: sections/11-Contributors.tex
\newpage
\section*{Contributors}
Qi Zhu$^{1\dagger}$*,
Deyi Ji$^{1\dagger}$*,
Hanjie Xu$^{1\dagger}$*,
Jun Liao$^1$*,
Lingyu Lu$^1$*,
Haowei Wang$^1$*,
Siqi Li$^1$*,
Pei Liu$^1$*,
Kaiwen Zheng$^1$$^\dagger$,
Shuo Wang$^1$*,
Chengji Qiu$^1$*,
Shanwen Tan$^1$*,
Qiqi Wang$^1$,
Yuxiang Xu$^1$,
Xin Zhang$^1$,
Zihao Xie$^1$,
Jiale Yang$^1$, 
Yixiang Zhou$^1$,
Dayi Zhu$^1$,
Yifan Ye$^1$, 
Cheng Chen$^1$,
Jiayi Ji,
Shaofeng Zhang,
Zhihang Zhong,
Xue Yang,
Yan Wang,
Tianrun Chen$^1$$^\ddagger$,

$^1$\href{http://www.kokoniworld.hk/}{KOKONI 3D, Moxin Technology}

$^\dagger$Project Lead, *Core Technical Contribution, $^\ddagger$Corresponding Authors